%% file: main.tex
\documentclass[10pt]{article}
\PassOptionsToPackage{type1}{cabin}
\usepackage[citestyle=numbers]{colab}
\definecolor{tcMainRow}{HTML}{EDF4FA}

\makeatletter
\DeclareRobustCommand\onedot{\futurelet\@let@token\@onedot}
\def\@onedot{\ifx\@let@token.\else.\null\fi\xspace}
\makeatother
\newcommand{\eg}{\emph{e.g}\onedot}
\newcommand{\ie}{\emph{i.e}\onedot}

\title{Touch in the Loop: Hierarchical Visuo-Tactile World Action Models for Contact-Rich Manipulation}
\author{%
  Moyang~Liu$^{1,3*}$ \quad
  Chen~Gao$^{1,2*\ddagger}$ \quad
  Yuhang~Zheng$^{2*}$ \quad
  Yujie~Zang$^{2}$ \quad
  Qingda~Hu$^{4}$ \\
  Yupeng~Zheng$^{5}$ \hspace{0.2em}
  Yizhou~Hong$^{1}$ \hspace{0.2em}
  Zhiwei~Yang$^{4}$ \hspace{0.2em}
  Shuicheng~Yan$^{2\dagger}$ \hspace{0.2em}
  Si~Liu$^{1\dagger}$ \hspace{0.2em}
  Wenchao~Ding$^{3,4\dagger}$
}
\institution{%
  $^{1}$Beihang University, Beijing, China \\[4pt]
  $^{2}$National University of Singapore, Singapore \\[4pt]
  $^{3}$TARS Robotics, Shanghai, China \\[4pt]
  $^{4}$Fudan University, Shanghai, China \\[4pt]
  $^{5}$Institute of Automation, Chinese Academy of Sciences, Beijing, China \\[4pt]
  {\small $^{*}$Equal contribution \quad
  $^{\dagger}$Corresponding authors \quad
  $^{\ddagger}$Project leader}
}
\labname{Colab}
\colabdate{December 2026}
\paperurl{}
\githuburl{}
\huggingfaceurl{}
\dataurl{}
\colabrunningtitle{Touch in the Loop: Hierarchical Visuo-Tactile World Action Models for Contact-Rich Manipulation}

\begin{document}
\maketitle
\input{sec/0_abstract}
\input{figures/teaser}
\input{sec/1_intro}

\input{sec/2_relatedwork}
\input{sec/3_dataset}
\input{sec/4_method}
\input{sec/5_experiments}
\input{sec/6_conclusion}

{\small
\bibliographystyle{\colabbibstyle}
\bibliography{main}
}
\input{sec/X_suppl}
\end{document}

%% file: sec/0_abstract.tex
\begin{colababstract}
We introduce \textbf{TouchAtlas}, a large-scale vision-tactile-language-action dataset of $32{,}081$ multimodal trajectories across $105$ tasks and $26$ contact behaviors, capturing diverse within-task strategies, shared contact behaviors under different task constraints, and outcomes spanning success, recovery, partial success, and failure.
We further propose \textbf{TouchCompass}, a hierarchical visuo-tactile world action modeling paradigm that closes the tactile feedback loop at both the execution and prediction levels.
Specifically, touch is integrated across three timescales. A slow visuo-tactile world action model jointly predicts future visual observations, tactile signals, and actions. A fast module corrects current actions with live touch. An intermediate module aggregates live touch and the resulting corrections into an Interaction State that modulates the ongoing denoising of the next chunk.
In real-world experiments, TouchCompass achieves an average task score of $73.75$, outperforming the strongest baseline by $23$ points, and additional pretraining on TouchAtlas further raises it to $79.75$. Experiments show robustness to contact perturbations, as well as generalization to unseen objects and initial positions.
\newline
Project Page (Data, Code \& Models): \url{https://bl9cksheep.github.io/touch-in-the-loop/}.
\end{colababstract}

%% file: figures/teaser.tex
\begin{figure}[htbp]
    \vspace{-2mm}
    \centering
    \includegraphics[width=\textwidth]{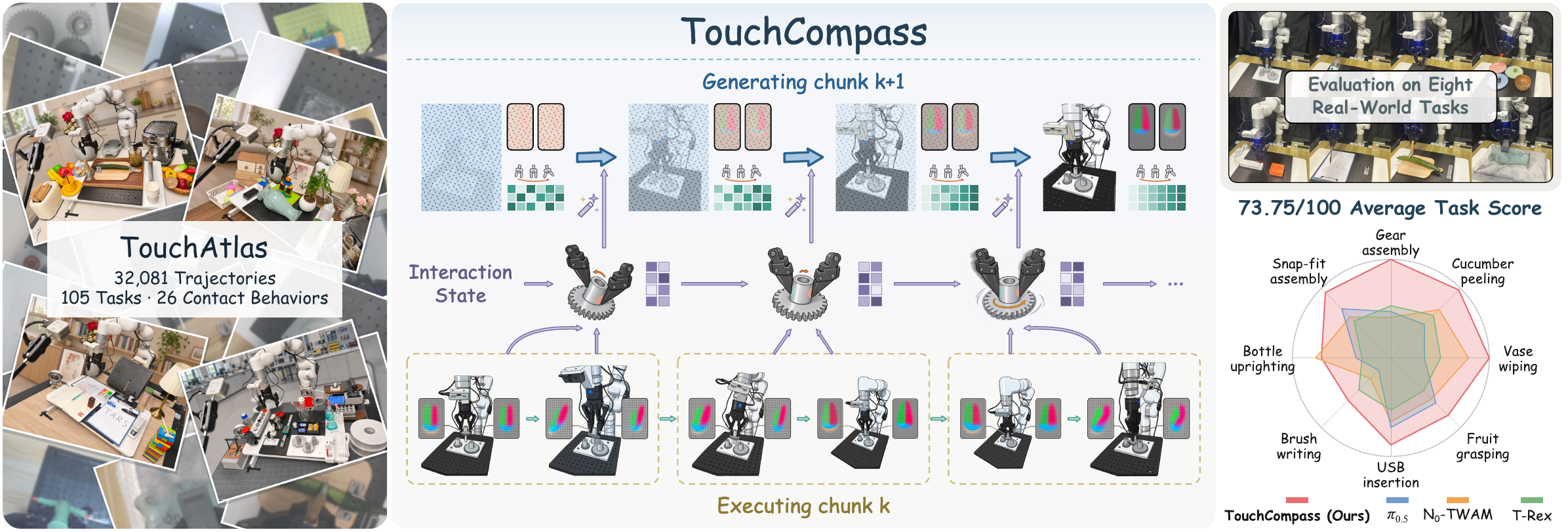}
    \caption{
    \textbf{TouchAtlas and TouchCompass.}
    \textbf{Left:} TouchAtlas comprises diverse $32{,}081$ trajectories across $105$ manipulation tasks and $26$ contact behaviors.
    \textbf{Middle:} TouchCompass introduces a new hierarchical
    paradigm that integrates touch across three timescales.
    \textbf{Right:} TouchCompass achieves superior performance in real-world contact-rich tasks.
    }
    \label{fig:teaser}
    \vspace{-4mm}
\end{figure}

%% file: sec/1_intro.tex
\section{Introduction}
\label{sec:intro}

\input{figures/comparison}

Contact-rich manipulation requires robots to detect subtle contact changes that can determine success or failure~\cite{lee2019making,yu2023mimictouch}. Tactile sensing reveals contact states that are difficult to distinguish visually, such as a slight tilt causing a seemingly aligned gear to catch during insertion~\cite{dong2021tactile,xu2023visual,wang2025touch2shape}.

Efforts to better use touch in robotic manipulation have advanced datasets and models. Recent visuo-tactile datasets record synchronized visual observations, tactile signals, and robot actions across a growing range of real-world manipulation tasks~\cite{zhu2026touch,wu2026freetacman,zheng2026omnivta}. Tactile-conditioned policies combine visual observations with fingertip tactile signals, enabling robots to adapt to contact changes~\cite{huang20243d,huang2025tactile,li2025adaptive,guzey2024see,li2026vla}.

Despite these advances, increasing task coverage and trajectory counts alone does not ensure tactile diversity. Demonstrations within a task often repeat similar successful strategies, shared contact behaviors are not systematically represented across different task constraints, and routine successes reveal little about how contact evolves during failures and recoveries. To address these limitations, we introduce \textbf{TouchAtlas}, a large-scale vision-tactile-language-action dataset comprising $32{,}081$ trajectories across $105$ manipulation tasks and $26$ contact behaviors, with aligned multimodal observations and fine-grained annotations. Data collection spans three complementary dimensions: within-task strategies that vary force, contact mode, slip, motion speed, and stability; cross-task contact behaviors under different goals, object conditions, and constraints; and interaction processes and outcomes encompassing success, recovery, partial success, and failure. These dimensions capture diverse contact dynamics and how operators respond to deviations during manipulation.

On the model side, existing paradigms incorporate touch at different stages of sensing, prediction, and execution, as illustrated in Fig.~\ref{fig:paradigm_comparison}.
(1) \textit{Tactile-conditioned policies} (Fig.~\ref{fig:paradigm_comparison}(a)) use touch only as an input to action chunk generation. Each chunk is predicted from the tactile observation available when generation begins and is then executed open-loop. As a result, contact changes during execution are not perceived in a timely manner.
(2) \textit{High-frequency tactile feedback} (Fig.~\ref{fig:paradigm_comparison}(b)) establishes a closed loop at the execution level, in which live touch corrects actions within the current chunk~\cite{zheng2026omnivta,xue2025reactive,niu2026t}. However, this loop is confined to execution: live touch refines actions that have already been predicted, but is not incorporated into the prediction process itself. Consequently, corrections are restricted to local adjustments around a nominal chunk predicted from earlier contact, while the predictor remains uninformed of both the evolving contact state and the corrections applied to its outputs.
In both paradigms, live touch remains excluded from the action prediction loop.

To address this limitation, we introduce \textbf{TouchCompass}, a hierarchical visuo-tactile world action modeling paradigm that closes the feedback loop at both the execution and prediction levels (Fig.~\ref{fig:paradigm_comparison}(c)). While the current chunk is executed, live touch corrects the current actions and is simultaneously streamed into the ongoing generation of the next chunk, so that subsequent predictions are informed by contact as it unfolds. Specifically, TouchCompass integrates touch across three timescales:
(i) at the slow timescale, a visuo-tactile world action model (WAM) jointly predicts future visual observations, tactile signals, and actions to model contact dynamics;
(ii) at the fast timescale, Contact-Reactive Action Correction (CRAC) corrects current actions using live touch referenced against predicted touch; and
(iii) at the intermediate timescale, Streaming Interaction Modulation (SIM) aggregates live touch and the resulting corrections into a continuously updated Interaction State, which modulates the ongoing denoising of the next chunk.
Together, these coordinated loops enable touch sensed during execution to shape both immediate actions and subsequent predictions, while keeping each new chunk consistent with the corrections already applied. The main contributions of this paper are as follows:


\begin{itemize}
    \item We introduce \textbf{TouchAtlas}, a large-scale, finely annotated vision-tactile-language-action dataset, with systematic diversity in within-task strategies, cross-task contact behaviors, and interaction processes and outcomes.
    
    \item We propose \textbf{TouchCompass}, a hierarchical visuo-tactile WAM paradigm that closes the tactile feedback loop at both the execution and prediction levels by streaming live touch into ongoing action prediction.
    
    \item We develop SIM and CRAC to coordinate tactile feedback across prediction and execution, adapting future predictions while correcting current actions.
    
    \item We achieve state-of-the-art performance on $8$ real-world contact-rich manipulation tasks, with extensive experiments demonstrating robustness to contact perturbations, generalization, and the effectiveness of TouchAtlas data.
\end{itemize}

%% file: figures/comparison.tex
\begin{figure*}[!t]
    \centering
    \includegraphics[width=\textwidth]{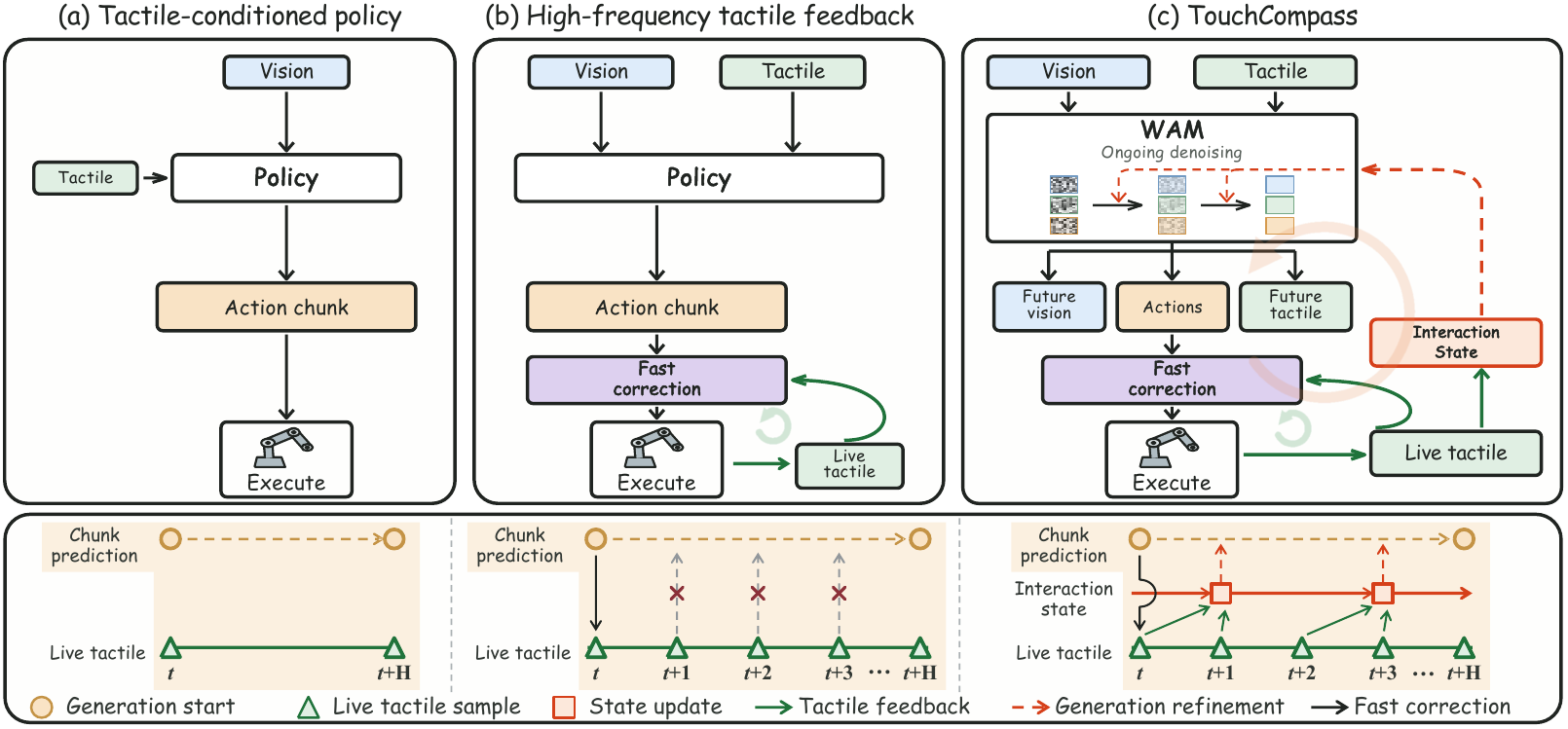}
    \caption{
    \textbf{Comparison of tactile feedback paradigms.}
    (a) Tactile-conditioned policies use touch as inputs, and each chunk is predicted and executed open-loop. (b) High-frequency tactile feedback closes a loop at the execution level, \ie, live touch corrects predicted actions but is not incorporated into action prediction. (c) TouchCompass closes the loop at both the execution and prediction levels, \ie, live touch corrects current actions and is simultaneously streamed into the ongoing prediction of the next chunk. 
    The timelines below illustrate the relation between live touch and chunk prediction.
    }
    \label{fig:paradigm_comparison}
\end{figure*}

%% file: sec/2_relatedwork.tex
\section{Related Work}
\label{sec:related_work}

\paragraph{Tactile Sensing for Robotic Manipulation.}
Touch provides local contact information that is difficult to infer from vision alone. Visuo-tactile policies condition action generation on tactile and visual observations~\cite{huang20243d,li2025adaptive,helmut2026tactile,wu2025tacdiffusion, nie2026contact}, vision-language-action models incorporate touch via multimodal alignment and tactile feedback~\cite{huang2025tactile,bi2026vla,cheng2026omnivtla}, and predictive approaches forecast future tactile signals or latents to anticipate contact evolution~\cite{ye2025learning,zang2026tacforesight, zheng2026interaction}. Other work exploits high-frequency tactile feedback during execution: EquiTac performs real-time residual rotation correction~\cite{zhu2026residual}, RDP pairs a slow diffusion policy with fast tactile feedback~\cite{xue2025reactive}, T-Rex adds an asynchronous tactile expert~\cite{niu2026t}, and OmniVTA couples visuo-tactile prediction with reflexive control~\cite{zheng2026omnivta}. These approaches close the tactile loop only at execution, whereas TouchCompass further incorporates live touch into action prediction.


\paragraph{World Action Models for Robotic Manipulation.}
World action models (WAMs) couple future observation prediction with action generation, either in cascade~\cite{du2023learning,du2024video,yang2025roboenvision} or jointly~\cite{zhu2025unified,ye2026world,li2026causal,bi2026motus, jin2026tacwam, wu2026tactilewam}, but predominantly model visual dynamics.
Recent work extends predictive modeling to touch. VT-WM learns visuo-tactile dynamics for planning~\cite{higuera2026visuo}, and other methods synthesize imagined visuo-tactile trajectories for policy learning and post-training~\cite{qin2026dextouch,liu2026taco}. More closely related to our approach, Dream-Tac, VT-WAM, and $N_0$-TWAM jointly model future visual observations, tactile signals, and actions~\cite{lou2026dream,tian2026vt,team2026n_0}. However, they condition each prediction on observations available before generation, without incorporating newly arriving tactile feedback into the ongoing generative process. TouchCompass incorporates streaming tactile feedback into ongoing multimodal denoising, keeping future predictions informed by contact changes during execution.

%% file: sec/3_dataset.tex
\section{TouchAtlas Dataset}

\input{tables/datasets_comparison}
\input{figures/TouchAtlas}
TouchAtlas comprises 32,081 trajectories across 105 tasks and 26 contact behaviors, each pairing a language instruction with synchronized visual observations, tactile observations from both fingertips, and robot actions. A collection protocol prescribes how operators vary applied force, contact mode, slip, stability, and execution speed, as well as the intended execution paths and outcomes; both the prescribed conditions and the actual outcomes are recorded as per-trajectory annotations. Tab.~\ref{tab:dataset_comparison} compares TouchAtlas with existing datasets. As shown in Fig.~\ref{fig:dataset_statistics}, tasks are grouped into five families by manipulation goal (Handling, Assembly, Operating, Surfacework, and Processing) and, within each family, by shared contact behavior; \eg, pressing covers pushing a button, applying a stamp, and stapling paper.



TouchAtlas captures three dimensions of diversity in contact-rich manipulation. First, demonstrations within each task cover different interaction strategies through variations in applied force and contact mode, deliberate induction of slip, and other interventions. During USB insertion, for example, the plug may enter the port straight on or contact its rim on one side first. When the plug meets resistance, the grip force, insertion force, and approach speed can influence whether it remains stable or slips between the fingertips. Second, tasks are organized to capture shared contact behaviors under different physical constraints. Wiping a vase and writing with a brush, for example, both require sustained contact during motion. The wiping tool must follow the curvature of the vase, while brush writing requires control over how the brush tip contacts the paper throughout each stroke. Third, trajectories vary in both execution and outcome. During gear assembly, a gear may slide directly onto the shaft or catch on one side. If it catches, the operator may realign it and complete the insertion, or the gear may remain jammed.

%% file: tables/datasets_comparison.tex
\begin{table*}[!t]
    \centering
    \caption{\textbf{Comparison of tactile manipulation datasets.}}
    \label{tab:dataset_comparison}

    \footnotesize
    \setlength{\tabcolsep}{3pt}
    \renewcommand{\arraystretch}{1.18}

    \resizebox{\textwidth}{!}{
    \begin{tabular}{@{}lcccccccc@{}}
        \toprule
        & \multicolumn{3}{c}{\textbf{Collection setup}}
        & \multicolumn{2}{c}{\textbf{Scale}}
        & \multicolumn{3}{c}{\textbf{Contact data}} \\
        \cmidrule(lr){2-4}
        \cmidrule(lr){5-6}
        \cmidrule(lr){7-9}

        \textbf{Dataset}
        & \textbf{Collection}
        & \textbf{Embodiment}
        & \textbf{Sensor}
        & \textbf{Traj.}
        & \textbf{Tasks}
        & \textbf{Variation}
        & \shortstack{\textbf{Additional} \textbf{Outcome}}
        & \textbf{Annotations} \\
        \midrule

        ViTaMIn~\cite{liu2025vitamin}
        & UMI & Gripper & Visuotactile
        & 747 & 6
        & --- & Retries & --- \\

        Touch in the Wild~\cite{zhu2026touch}
        & UMI & Gripper & Flexible array
        & 2,700+ & 43
        & --- & --- & --- \\

        FreeTacMan~\cite{wu2026freetacman}
        & UMI & Gripper & Visuotactile
        & 10,000+ & 50
        & --- & --- & --- \\

        HapTile~\cite{alian2026haptile}
        & Robot & Gripper & Visuotactile
        & 1,726 & 38
        & --- & --- & Marker scores \\

        RoboTacDex~\cite{wang2026robotacdex}
        & Robot & Dex. hands & Force/proximity
        & 6,000+ & 19
        & --- & --- & Task/skill labels \\

        T-Rex~\cite{niu2026t}
        & Robot & Dex. hands & Visuotactile
        & 7,755 & 12
        & --- & --- & --- \\

        OmniVTA~\cite{zheng2026omnivta}
        & UMI + Robot & Gripper & Visuotactile
        & 21,879 & 86
        & --- & Limited recovery & --- \\

        \midrule
        \textbf{TouchAtlas}
        & Robot & Gripper & Visuotactile
        & \textbf{32,081} & \textbf{105}
        & \textbf{5 factors}
        & \textbf{Rec. / Part. succ. / Fail.}
        & \textbf{Trial metadata} \\
        \bottomrule
    \end{tabular}
    }
\end{table*}

%% file: figures/TouchAtlas.tex
\begin{figure*}[!t]
    \centering
    \includegraphics[width=\textwidth]{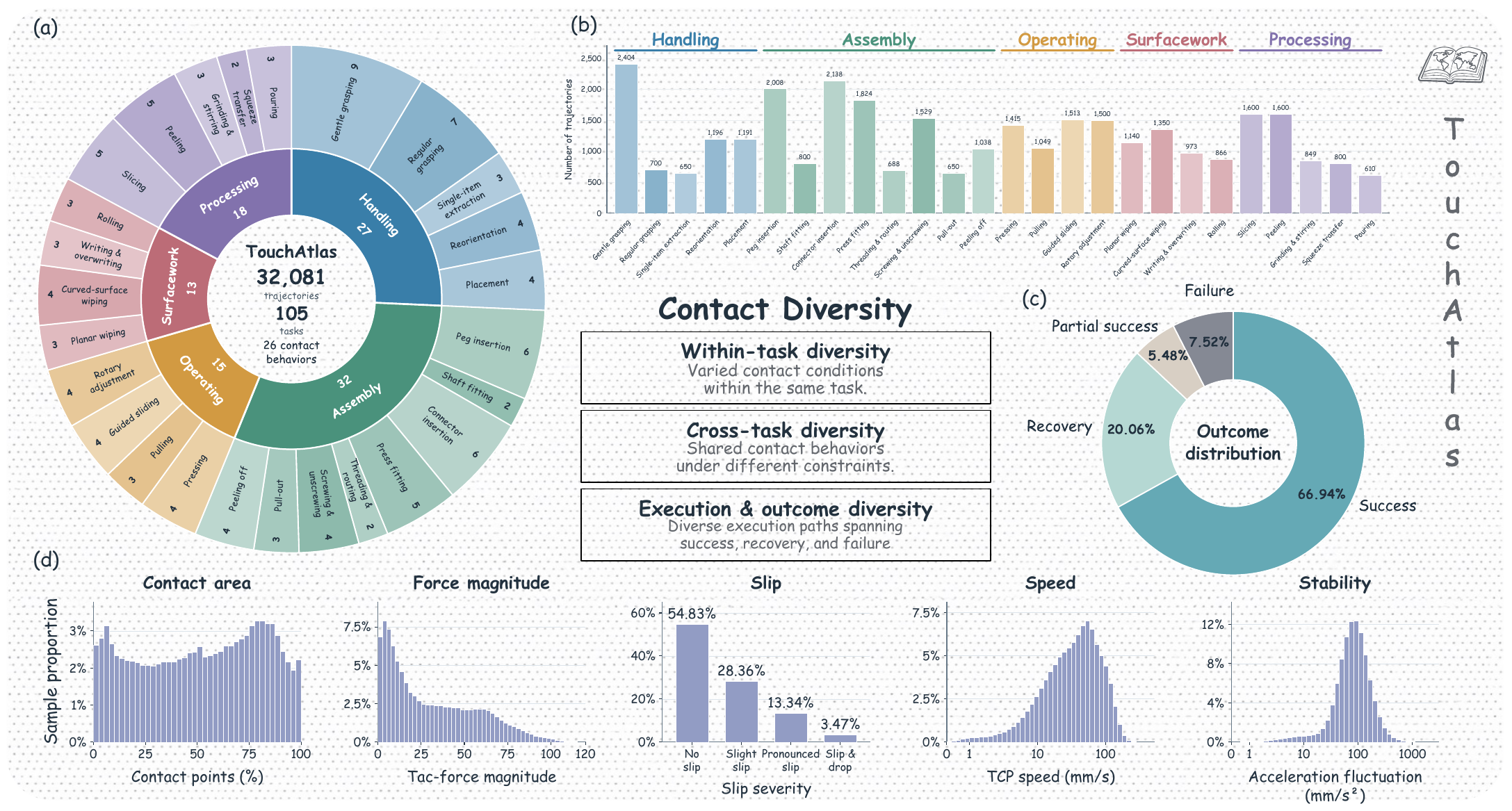}
    \caption{\textbf{Overview of TouchAtlas.}
   The dataset captures contact diversity in within-task interaction, cross-task behaviors, and outcomes.
    (a) Organization of $105$ tasks into five task families spanning $26$ contact behaviors.
    (b) Trajectory counts for each contact behavior.
    (c) Distribution of execution outcomes.
    (d) Distributions of contact area, force magnitude, slip severity, execution speed, and stability.}
    \label{fig:dataset_statistics}
\end{figure*}

%% file: sec/4_method.tex
\section{TouchCompass}

\input{figures/TouchCompass}

TouchCompass introduces a hierarchical visuo-tactile world action modeling paradigm that incorporates live tactile feedback into both current execution and ongoing prediction.
In Fig.~\ref{fig:touchcompass}, the robot executes chunk $k$ while a visuo-tactile world action model (WAM) generates chunk $k+1$.

\subsection{Architecture Overview}


Fig.~\ref{fig:touchcompass} organizes TouchCompass into three interacting timescales.
At the slow timescale, the WAM jointly predicts visual observations, tactile observations, and actions over a shared horizon.
Given a language instruction $\ell$ and the observed interaction history
$\mathcal{H}_k=(o^v_{<k},o^t_{<k},a_{<k})$,
it generates a multimodal chunk
$\hat{X}_k=(\hat{z}^v_k,\hat{z}^t_k,\hat{a}_k)$,
where $\hat{z}^v_k$ and $\hat{z}^t_k$ are predicted visual and tactile latent sequences, and $\hat{a}_k$ is the nominal action sequence.
The expert branches in Fig.~\ref{fig:touchcompass}(a) jointly denoise these sequences, coupling action generation with predicted visual and tactile consequences.

During execution of chunk $k$, CRAC refines current actions using tactile feedback (Fig.~\ref{fig:touchcompass}(c)), while SIM aggregates incoming interactions, including action residuals, into a recurrent Interaction State (Fig.~\ref{fig:touchcompass}(b)).
This state accumulates contact and correction information available so far and modulates subsequent denoising steps for chunk $k+1$ without restarting generation, enabling generation-time adaptation to current execution.

\subsection{Visuo-Tactile World Action Model}

\paragraph{Joint prediction.}
The WAM models the conditional joint distribution
\begin{equation}
p_\theta(z^v_k,z^t_k,a_k \mid \mathcal{H}_k,\ell),
\label{eq:tc_joint}
\end{equation}
where $z^v_k$ and $z^t_k$ denote visual and tactile latent sequences, and
$a_k=(a_{k,1},\ldots,a_{k,H})$ contains $H$ actions over the same horizon.
The visual and tactile encoders encode camera and fingertip images using a Wan VAE~\cite{wan2025wan}.
An action encoder maps actions to action tokens, and a T5 text encoder~\cite{raffel2020exploring} maps instruction $\ell$ to conditioning tokens $L$.

\input{figures/components}
\noindent\begin{minipage}[t]{0.49\textwidth}
\vspace{0pt}
\paragraph{MoT backbone and asymmetric attention.}
The WAM uses a Mixture-of-Transformers (MoT) backbone with visual, tactile, and action experts.
At each shared attention layer, the experts compute queries, keys, and values from their respective token streams and concatenate them across modalities into $Q$, $K$, and $V$.
The masked attention output is split back into the three streams:
\begin{equation}
Y =
\operatorname{softmax}
\left(
\frac{QK^\top}{\sqrt{d_h}} + M
\right)V,
\label{eq:tc_attention}
\end{equation}
where $d_h$ is the attention head dimension and $M$ is the attention mask.
Among visual, tactile, and action tokens, visual queries attend only to visual keys; tactile and action queries attend to all three modalities.
Historical tokens use causal attention, while prediction tokens attend to permitted historical context.
Historical queries cannot attend to prediction tokens, preventing access to future targets. Fig.~\ref{fig:mot_attention_mask} illustrates the attention mask.
\end{minipage}\hfill
\begin{minipage}[t]{0.47\textwidth}
\vspace{0pt}
\input{figures/mot_attention_mask}
\end{minipage}

\paragraph{Multimodal flow matching.}
We generate the three sequences using conditional flow matching~\cite{lipman2022flow}.
For each modality $q\in\{v,t,a\}$, let $x^q$ denote its clean target sequence.
Given Gaussian noise $\epsilon^q\sim\mathcal{N}(0,I)$ and flow time $\sigma^q\in[0,1]$, the interpolation path and target velocity are

\begin{equation}
x^q_{\sigma^q}
=
(1-\sigma^q)x^q+\sigma^q\epsilon^q,
\qquad
u^q=\epsilon^q-x^q.
\label{eq:tc_flow}
\end{equation}

Let $X_\sigma=(x^v_{\sigma^v},x^t_{\sigma^t},x^a_{\sigma^a})$ collect the noisy sequences and $\boldsymbol{\sigma}=(\sigma^v,\sigma^t,\sigma^a)$ their flow times.
Given $c_k$, the WAM estimates a velocity field $v^q_\theta(X_\sigma,\boldsymbol{\sigma}\mid c_k)$ per modality.
Integrating these fields from noise to clean samples yields $\hat{X}_k$.

\subsection{Tactile Feedback in Asynchronous Execution}

While chunk $k$ is executed, the WAM initializes generation of chunk $k+1$ using its prediction $\hat{X}_k$ and the encoded observed history $H_k^{\mathrm{obs}}$ obtained from $\mathcal{H}_k$:
\begin{equation}
c_{k+1}
=
(L,H_k^{\mathrm{obs}},\hat{X}_k).
\label{eq:tc_context}
\end{equation}
After chunk $k$ is executed, its observations and issued actions replace $\hat{X}_k$ in the rolling history.
During generation, this initial context remains fixed, while CRAC refines current actions and SIM supplies updated interaction tokens.

\begingroup
\setlength{\abovedisplayskip}{6pt plus 1pt minus 1pt}
\setlength{\belowdisplayskip}{6pt plus 1pt minus 1pt}
\setlength{\abovedisplayshortskip}{0pt}
\setlength{\belowdisplayshortskip}{6pt plus 1pt minus 1pt}

\paragraph{Contact-Reactive Action Correction.}
At tactile feedback step $i$ of chunk $k$, CRAC receives the observed fingertip image $o^t_{k,i}$, the temporally corresponding predicted tactile latent $\hat{z}^t_{k,i}$, and the robot state $s_{k,i}$.
The predicted touch provides a reference for the contact expected under the nominal action sequence.

In Fig.~\ref{fig:touchcompass_components}(b), CRAC separately encodes observed tactile, predicted tactile, and robot state, fusing their features through an MLP.
Two heads predict an action residual $\Delta a_{k,i}$ and a gate $g_{k,i}$ controlling the correction magnitude:
\begin{equation}
a^{\mathrm{ref}}_{k,i}
=
\hat{a}_{k,i}
+
g_{k,i}\odot\Delta a_{k,i},
\label{eq:tc_crac}
\end{equation}
where $\hat{a}_{k,i}$ is the nominal action aligned with feedback step $i$.
CRAC updates the refined action at the tactile feedback rate, and the robot uses the latest available refinement.

\paragraph{Streaming Interaction Modulation.}
SIM aggregates the feedback used by CRAC and its predicted action residuals to modulate the ongoing denoising of the next chunk.
Every $m$ tactile feedback steps, an encoder $E$ maps the recent interaction sequence to a feature $e_{k,j}$.
A lightweight GRU~\cite{cho2014learning} updates a recurrent hidden state $h_{k,j}$, which is projected into Interaction State tokens $S_{k,j}$ (Fig.~\ref{fig:touchcompass_components}(a)):
\begin{equation}
\begin{aligned}
e_{k,j}
&=E\left(
\left[
(o^t_{k,i},\hat{z}^t_{k,i},s_{k,i},\Delta a_{k,i})
\right]_{i=(j-1)m+1}^{jm}
\right),\\
h_{k,j}
&=\operatorname{GRU}(e_{k,j},h_{k,j-1}),
\quad S_{k,j}=P(h_{k,j}),
\end{aligned}
\label{eq:tc_sim_state}
\end{equation}
where $j$ indexes SIM updates within chunk $k$.

The interaction tokens modulate the tactile and action experts through cross-attention: denoising features provide queries, and the latest available interaction tokens provide keys and values.
Let $j(d)$ denote the most recent SIM update completed before denoising step $d$ begins.
The feedback-conditioned velocity estimate for $q\in\{t,a\}$ is
\begin{equation}
\hat{u}^{q}_{k+1,d}
=
v^q_\theta
\left(
X_{k+1,\boldsymbol{\sigma}_d},
\boldsymbol{\sigma}_d
\mid c_{k+1},S_{k,j(d)}
\right).
\label{eq:tc_sim_denoise}
\end{equation}
The visual expert retains its visual conditioning under the asymmetric attention design.

\subsection{Training}
\label{sec:tc_training}

We train TouchCompass in three stages: first training the WAM for joint multimodal prediction, then training CRAC to refine its nominal actions, and finally freezing CRAC to jointly train SIM and the WAM.

\paragraph{Visuo-Tactile WAM.}
We train on aligned TouchAtlas trajectories to predict the next multimodal chunk from observed interaction history.
Using $c_k=(L,H_k^{\mathrm{obs}})$ and target velocity $u^q$ in Eq.~\eqref{eq:tc_flow}, we minimize
\begin{equation}
\mathcal{L}_{\mathrm{FM}}
=
\sum_{q\in\{v,t,a\}}
\lambda_q
\mathbb{E}
\left[
\left\|
v^q_\theta(X_\sigma,\boldsymbol{\sigma}\mid c_k)
-
u^q
\right\|_2^2
\right].
\label{eq:tc_loss_fm}
\end{equation}

\vspace{-14pt}

\paragraph{Contact-Reactive Action Correction.}
The trained WAM generates action and tactile predictions on a separate set of demonstrations comprising success and recovery.
Using tactile observations and robot states with corresponding predicted tactile latents, CRAC matches the refined action to the temporally aligned demonstrated action $a^\star_{k,i}$:
\begin{equation}
\mathcal{L}_{\mathrm{CRAC}}
=
\mathbb{E}_{k,i}
\left[
\left\|
\hat{a}_{k,i}
+
g_{k,i}\odot\Delta a_{k,i}
-
a^\star_{k,i}
\right\|_2^2
\right].
\label{eq:tc_loss_crac}
\end{equation}

\vspace{-12pt}

\paragraph{Streaming Interaction Modulation.}
Finally, we freeze CRAC and jointly train SIM and the WAM on pairs of consecutive chunks, using the initial context $c_{k+1}$ in Eq.~\eqref{eq:tc_context}.
We replay recorded tactile observations and robot states from chunk $k$ in temporal order, combining them with predicted touch to compute action residuals using the frozen CRAC.
SIM aggregates these inputs according to Eq.~\eqref{eq:tc_sim_state}.

At denoising step $d$, SIM constructs $S_{k,j(d)}$ using only the observation prefix available by that step.
The demonstrated sequence in chunk $k+1$ provides the target, with $q\in\{v,t,a\}$ and $\hat{u}^{v}_{k+1,d}$ denoting the visual velocity prediction:
\begin{equation}
\mathcal{L}_{\mathrm{SIM}}
=
\sum_q \lambda_q
\mathbb{E}\!\left[
\left\|\hat{u}^{q}_{k+1,d}-u^{q}_{k+1}\right\|_2^2
\right].
\label{eq:tc_loss_sim}
\end{equation}
Interaction tokens condition the tactile and action experts only.
The next-chunk prediction loss updates the WAM and backpropagates through $S_{k,j(d)}$ to train SIM.

\par
\endgroup

\input{tables/performance}

%% file: figures/TouchCompass.tex
\begin{figure*}[!t]
    \centering
    \includegraphics[width=\textwidth]{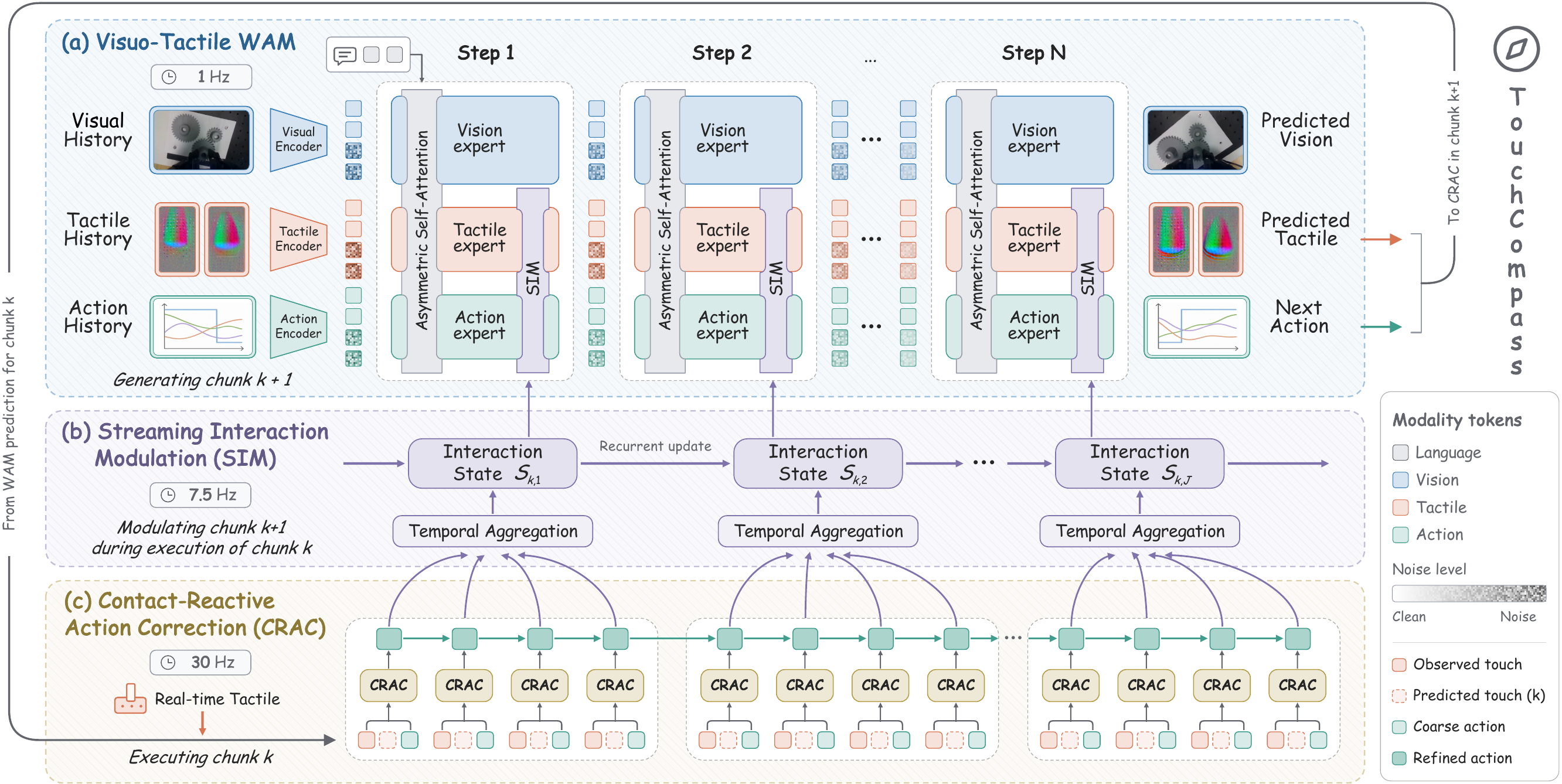}
    \caption{
    \textbf{Overview of TouchCompass.}
    While the robot executes chunk $k$, TouchCompass generates chunk $k+1$ through three coordinated timescales.
    (a) Conditioned on language, the visuo-tactile WAM jointly predicts future visual observations, tactile observations, and actions through multimodal denoising with asymmetric attention.
    The $1$\,Hz label denotes approximate generation throughput rather than the chunk execution rate.
    (b) Streaming Interaction Modulation (SIM) aggregates ongoing interactions into a recurrent Interaction State, supplying updated tokens to subsequent denoising steps for chunk $k+1$.
    (c) Contact-Reactive Action Correction (CRAC) uses observed touch, predicted touch, and the robot state to refine current actions.
    Together, CRAC and SIM incorporate live tactile feedback into both execution and ongoing prediction.
    }
    \label{fig:touchcompass}
\end{figure*}

%% file: figures/components.tex
\begin{figure*}[!t]
    \centering
    \includegraphics[width=\linewidth]{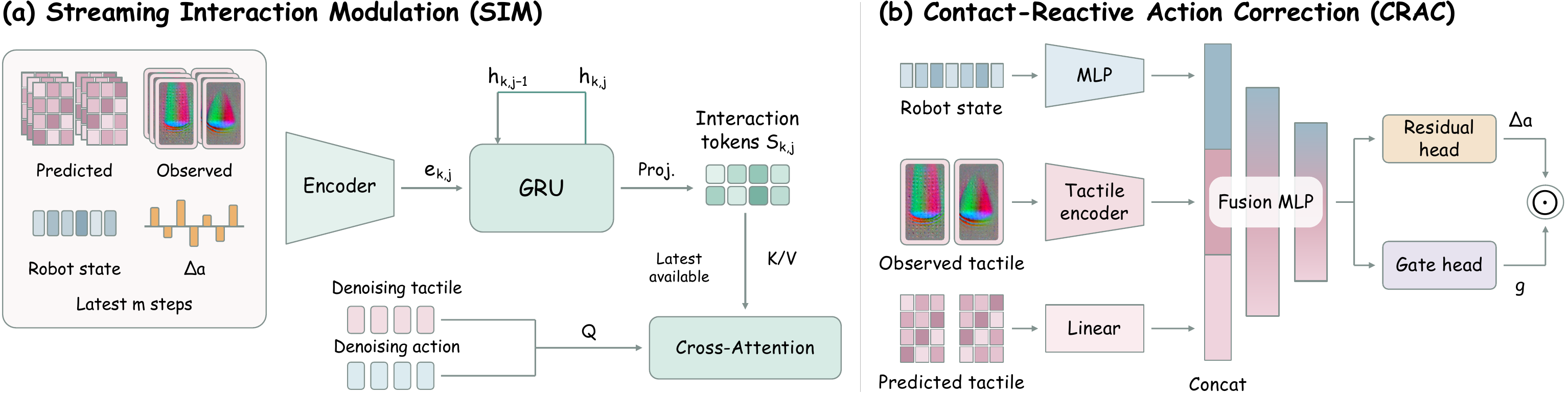}
    \caption{
    \textbf{Components of TouchCompass.}
    (a) SIM encodes the latest $m$ interaction steps and updates a recurrent hidden state via a GRU, projecting it into interaction tokens.
    Cross-attention uses denoising tactile and action features as queries and the latest available interaction tokens as keys and values.
    (b) CRAC fuses robot-state features, observed tactile features, and projected tactile predictions to estimate an action residual and a gate.
    Best viewed in color.
    }
    \label{fig:touchcompass_components}
\end{figure*}

%% file: figures/mot_attention_mask.tex
\captionsetup{type=figure}
    \centering
    \includegraphics[width=\linewidth]{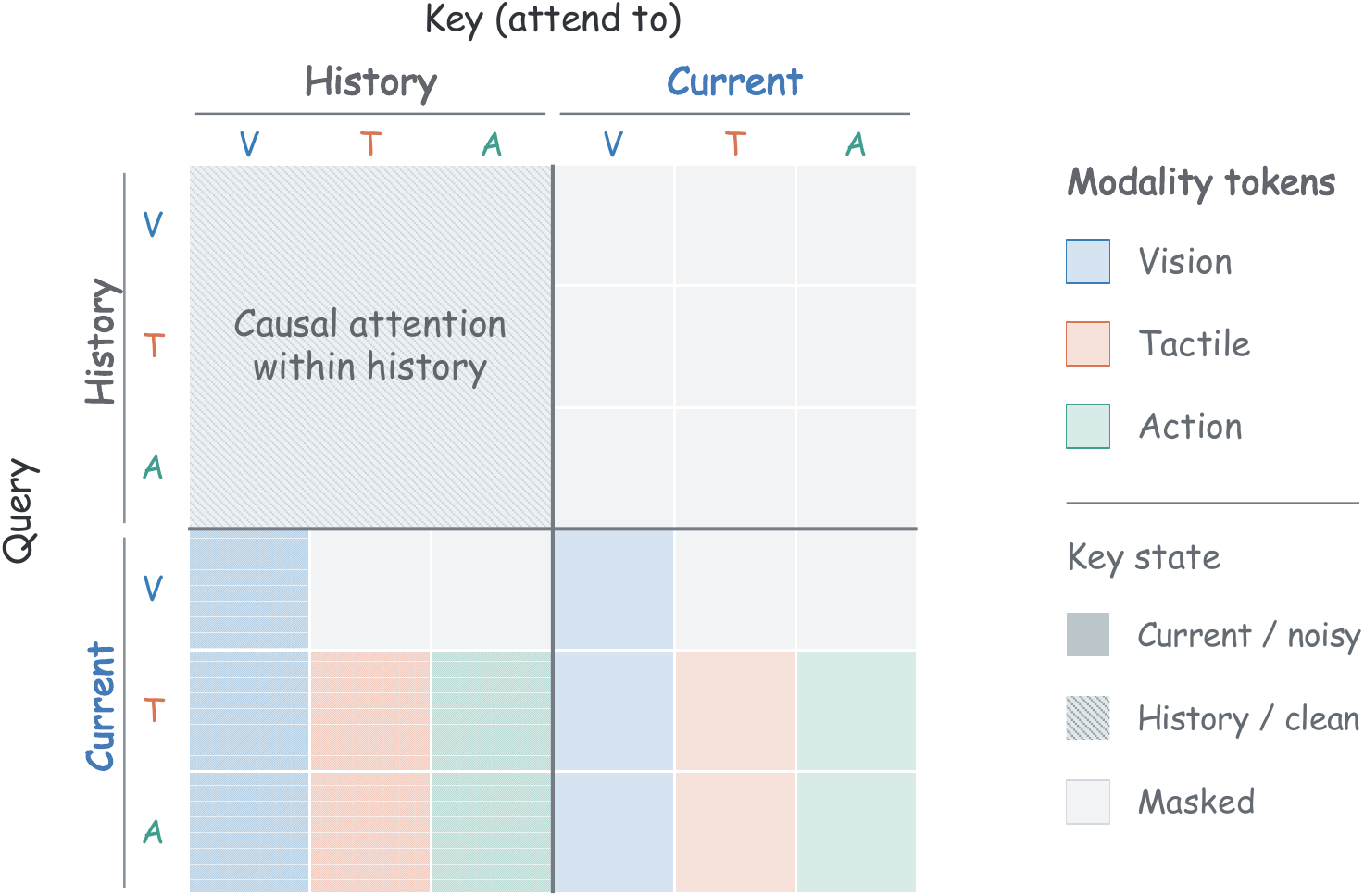}
    \caption{\textbf{Asymmetric MoT attention mask.} Visual queries attend only to visual keys, while tactile and action queries attend to all modalities. Historical queries use causal attention and cannot attend to current tokens.}
    \label{fig:mot_attention_mask}

%% file: tables/performance.tex
\begin{table*}[!t]
\centering
\caption{\textbf{Real-world manipulation performance.} Scores are normalized to 100 and averaged equally across tasks. Bold indicates the best result in each column. The last row additionally uses pretraining on all 105 TouchAtlas tasks.}
\label{tab:tc_main}

\small
\renewcommand{\arraystretch}{1.15}
\setlength{\tabcolsep}{3pt}

\resizebox{\textwidth}{!}{
\begin{tabular}{@{}l*{8}{@{\hspace{4pt}}c}@{\hspace{6pt}}>{\hspace{3pt}}c@{\hspace{3pt}}}
\toprule
{\footnotesize\textbf{Method}}
& \footnotesize\shortstack{\textbf{Gear}\\\textbf{assembly}}
& \footnotesize\shortstack{\textbf{Cucumber}\\\textbf{peeling}}
& \footnotesize\shortstack{\textbf{Vase}\\\textbf{wiping}}
& \footnotesize\shortstack{\textbf{Fruit}\\\textbf{grasping}}
& \footnotesize\shortstack{\textbf{USB}\\\textbf{insertion}}
& \footnotesize\shortstack{\textbf{Brush}\\\textbf{writing}}
& \footnotesize\shortstack{\textbf{Bottle}\\\textbf{uprighting}}
& \footnotesize\shortstack{\textbf{Snap-fit}\\\textbf{assembly}}
& {\footnotesize\textbf{Avg.} $\uparrow$} \\
\midrule
$\pi_{0.5}$~\cite{intelligence2025pi_}
& 40 & 41 & 29 & 55 & 60 & 15 & 30 & 60 & 41.25 \\
$\pi_{0.5}$ + tactile~\cite{intelligence2025pi_}
& 50 & 45 & 33 & 40 & 30 & 13 & 35 & 40 & 35.75 \\
RDP~\cite{xue2025reactive}
& 30 & 47 & 48 & 30 & 15 & 18 & 10 & 40 & 29.75 \\
Fast-WAM~\cite{yuan2026fast}
& 0 & 50 & 51 & 15 & 20 & 32 & 25 & 25 & 27.25 \\
LingBot-VA~\cite{li2026causal}
& 50 & 50 & 36 & 40 & 20 & 29 & 30 & 50 & 38.13 \\
Dream-Tac~\cite{lou2026dream}
& 30 & 26 & 31 & 45 & 20 & 12 & 30 & 40 & 29.25 \\
T-Rex~\cite{niu2026t}
& 45 & 52 & 43 & 40 & 45 & 39 & 25 & 45 & 41.75 \\
$N_0$-TWAM~\cite{team2026n_0}
& 35 & 59 & 67 & 50 & 55 & 25 & 65 & 50 & 50.75 \\
\midrule
\textbf{TouchCompass (Ours)}
& \textbf{85}
& 83
& 85
& 70
& 75
& 52
& 60
& 80
& 73.75 \\
\rowcolor{black!8}
w/ TouchAtlas Pretraining
& 80 & \textbf{90} & \textbf{88} & \textbf{75} & \textbf{85} & \textbf{65} & \textbf{70} & \textbf{85} & \textbf{79.75} \\
\bottomrule
\end{tabular}
}
\end{table*}

%% file: sec/5_experiments.tex
\providecommand{\tcExpFigure}[2]{\IfFileExists{#1}{\includegraphics[width=\linewidth]{#1}}{\fbox{\parbox[c][18mm][c]{0.93\linewidth}{\centering\small #2}}}}

\section{Experiments}
\label{sec:experiments}
We evaluate TouchCompass on real-world contact-rich manipulation tasks and assess robustness to contact perturbations, generalization to task variations, and the benefits of TouchAtlas data.
We evaluate all methods on an xArm7 platform equipped with a Robotiq 2F-85 gripper, two Xense G1-WS tactile sensors, and external and wrist-mounted RGB-D cameras.

\paragraph{Tasks and evaluation.}
The eight tasks in Tab.~\ref{tab:tc_main} cover alignment under occlusion, sustained surface contact, force regulation, and stability.
We conduct $20$ real-world trials per method and task, reporting scores on a $0$--$100$ scale.
Binary tasks use success percentages; cucumber peeling, vase wiping, and brush writing use mean task-specific scores ($0$--$5$) multiplied by $20$.
We average scores equally across tasks and use the same scoring criteria under perturbations.
Detailed scoring criteria and statistical significance analyses are provided in the appendix.

\paragraph{Training and inference.}
All methods share the downstream demonstrations.
The robot executes $18$-action chunks at $15$\,Hz ($1.2$\,s per chunk), while the WAM generates the next chunk in approximately $1.0$\,s using $5$ denoising steps on an NVIDIA A100 GPU.
With tactile observations at $30$\,Hz, SIM updates every four frames ($133$\,ms), and CRAC updates action residuals every $33$\,ms.
The robot applies the latest residual at each control step.
Baseline and implementation details are in the appendix.


\subsection{Real-World Manipulation Performance}

TouchCompass scores highest on seven of eight tasks, averaging $73.75$ and outperforming the strongest baseline, $N_0$-TWAM, by $23$ points (Tab.~\ref{tab:tc_main}).
Its largest gain over the best baseline per task is in gear assembly ($85$ vs.\ $50$), demonstrating effective contact-sensitive alignment.

\paragraph{Qualitative results.}
Fig.~\ref{fig:tc_feedback} compares observed and generated visual and tactile sequences for gear assembly and vase wiping.
The generated sequences capture changes in motion and contact during gear alignment and surface wiping; SIM connections indicate feedback from current execution to the ongoing generation of the next chunk.

\input{figures/case}

\subsection{Tactile Feedback Analysis}

\paragraph{Streaming modulation and fast correction.}
We ablate SIM and CRAC, including SIM with its initial state fixed during denoising (Tab.~\ref{tab:tc_modules}).
CRAC improves the four-task mean by only $1.00$ point without SIM, but by $13.75$ points with streaming SIM, reaching $70.50$.
With CRAC enabled, fixing the interaction state yields only $37.25$, suggesting that it may inject outdated contact biases into later denoising steps.
These results support coordinated execution-level and prediction-level feedback and highlight the importance of updating the interaction state during generation.

\begin{table}[!htbp]
\centering
\input{tables/ablation_modules}%
\hfill
\input{tables/jitter}
\end{table}

\paragraph{Motion continuity and tactile prediction quality.}
We compare SIM on/off with CRAC enabled on gear assembly and vase wiping (Tab.~\ref{tab:tc_jitter}).
Boundary jump and RMS jerk use end-effector targets issued at $15$\,Hz; tactile MAE and SSIM compare VAE-decoded predictions and aligned observations, both normalized to $[0,1]$. Together, these metrics assess whether streaming feedback improves both the continuity of issued motion commands and the agreement between predicted and observed tactile signals.
SIM reduces mean boundary jump from $5.391$ to $1.079$\,mm and RMS jerk by $86.5$\%, while reducing tactile MAE by $24.2$\% and increasing SSIM from $0.81866$ to $0.89147$.
These results support improved cross-chunk motion continuity and tactile prediction through streaming feedback.

Additional ablations show that removing future tactile prediction or masking observed touch reduces the four-task mean from $70.50$ to $34.25$ or $35.50$, respectively.
On gear assembly, streaming SIM scores $75$--$85$ across tested update intervals, versus $50$ without SIM, with the highest score at four frames.
These analyses and detailed metric definitions are provided in the appendix.

\subsection{Robustness and Generalization}
\newsavebox{\robustnesstable}
\input{tables/robustness}
\suppressfloats[t]
\begin{table*}[t]
\centering
\usebox{\robustnesstable}
\end{table*}

To assess whether tactile feedback supports adaptation to contact changes during execution, we evaluate gear assembly and vase wiping under contact perturbations: rotating the mounting plate during insertion and vertically displacing the vase during wiping (Tab.~\ref{tab:tc_robustness}).
These two perturbations test adaptation to changes in alignment during insertion and in surface contact during wiping, respectively.
We also evaluate visual perturbations, unseen objects, and position generalization, with details provided in the appendix.

TouchCompass leads under all evaluated variations, outperforming the strongest baseline on each task by $35$ points on gear assembly and $33$ points on vase wiping under contact perturbations.
These results support its ability to adapt to contact changes during execution.

\paragraph{Response to contact perturbations.}
Fig.~\ref{fig:gear_perturbation} compares responses to a mounting-plate rotation just before gear insertion.
Both variants initially adjust through CRAC using live touch.
Without SIM, the next chunk retains the insertion motion predicted from earlier contact, causing a sharp decrease in $\Delta z$ after the chunk switch and failure due to misalignment.
TouchCompass streams live touch and the resulting corrections into ongoing generation through SIM, allowing alignment to continue across the chunk boundary.

\input{figures/case2}


\subsection{Effect of TouchAtlas Training Data}
\label{sec:tc_data}

\paragraph{Recovery demonstrations for SIM.}
Including recovery demonstrations in SIM training improves performance under both standard conditions and contact perturbations (Tab.~\ref{tab:tc_robustness}).
Under perturbations, scores increase by $5$ points on gear assembly and $23$ points on vase wiping, supporting the value of recovery data for adapting to contact changes.

\paragraph{Multi-task pretraining.}
Pretraining on all $105$ TouchAtlas tasks before downstream training raises the eight-task mean from $73.75$ to $79.75$, improving seven of eight tasks (Tab.~\ref{tab:tc_main}).
Despite a slight decline in gear assembly, these results support the benefit of TouchAtlas pretraining for downstream manipulation.

%% file: figures/case.tex
\begin{figure*}[!t]
    \centering
    \includegraphics[width=\textwidth]{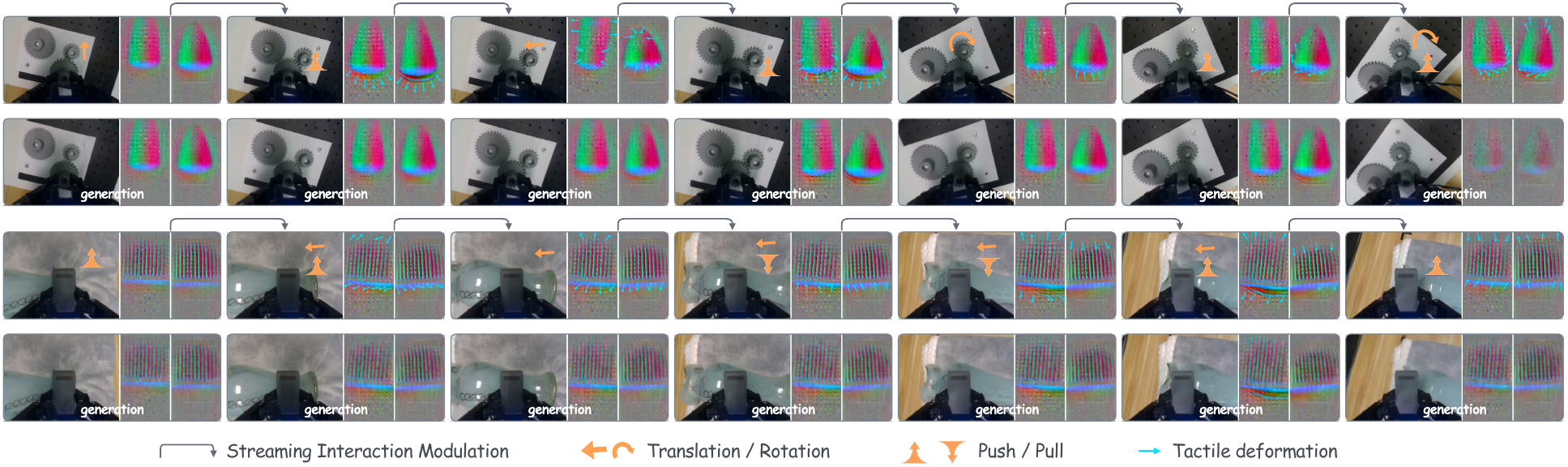}
    \caption{
    \textbf{Qualitative results on gear assembly and vase wiping.}
    The upper and lower pairs of rows show gear assembly and vase wiping, respectively, with time progressing from left to right. Within each pair, the first row shows observed RGB images and tactile images from both fingertips, while the second row shows the corresponding model-generated images. Orange arrows indicate translation, rotation, and push/pull motions; cyan arrows highlight tactile deformation; and gray connectors denote streaming interaction modulation (SIM).
    }
    \label{fig:tc_feedback}
\end{figure*}

%% file: tables/ablation_modules.tex
\begin{minipage}[t]{0.49\linewidth}
\centering
\caption{
\textbf{Contributions of SIM and CRAC.}
Fixed SIM holds the initial interaction state throughout denoising.
Bold indicates the best score in each column.
Training and implementation details of the ablation variants are provided in the appendix.
}
\label{tab:tc_modules}

\small
\renewcommand{\arraystretch}{1.15}
\setlength{\tabcolsep}{3pt}

\resizebox{\linewidth}{!}{
\begin{tabular}{@{}cccccccc@{}}
\toprule
\textbf{Setting}
& \textbf{SIM}
& \textbf{CRAC}
& \textbf{Gear}
& \textbf{Vase}
& \textbf{Brush}
& \textbf{Bottle}
& \textbf{Avg.} $\uparrow$ \\
\midrule
(a) & ---       & $\times$
& 40 & 53 & 20 & 50 & 40.75 \\
(b) & Streaming & $\times$
& 75 & 69 & 23 & \textbf{60} & 56.75 \\
(c) & ---       & $\checkmark$
& 50 & 55 & 17 & 45 & 41.75 \\
(d) & Fixed     & $\checkmark$
& 40 & 42 & 27 & 40 & 37.25 \\
\midrule
\textbf{Full model} & Streaming & $\checkmark$
& \textbf{85}
& \textbf{85}
& \textbf{52}
& \textbf{60}
& \textbf{70.50} \\
\bottomrule
\end{tabular}
}
\end{minipage}

%% file: tables/jitter.tex
\begin{minipage}[t]{0.49\linewidth}
    \centering
    \caption{
\textbf{Effect of SIM on motion continuity and tactile prediction.}
All metrics are averaged over real-robot rollouts on gear assembly
and vase wiping, with CRAC enabled in both settings.
Boundary jump is measured in mm and RMS jerk in mm/s$^3$.
}
    \label{tab:tc_jitter}

    \small
    \renewcommand{\arraystretch}{1.15}
    \setlength{\tabcolsep}{4pt}

    \resizebox{\columnwidth}{!}{
    \begin{tabular}{@{}ccccc@{}}
        \toprule
        & \multicolumn{2}{c}{\textbf{Motion continuity}}
        & \multicolumn{2}{c}{\textbf{Tactile prediction}} \\
        \cmidrule(lr){2-3}\cmidrule(lr){4-5}
        \textbf{Setting}
        & \textbf{Boundary jump} $\downarrow$
        & \textbf{RMS jerk} $\downarrow$
        & \textbf{MAE} $\downarrow$
        & \textbf{SSIM} $\uparrow$ \\
        \midrule
        w/o SIM
        & 5.391
        & 47,380.54
        & 0.03433
        & 0.81866 \\
        \textbf{Full model}
        & \textbf{1.079}
        & \textbf{6,411.76}
        & \textbf{0.02602}
        & \textbf{0.89147} \\
        \bottomrule
    \end{tabular}
    }
\end{minipage}

%% file: tables/robustness.tex
\begin{lrbox}{\robustnesstable}
\begin{minipage}{\textwidth}
\captionsetup{type=table}
\centering
\caption{\textbf{Robustness and generalization on gear assembly and vase wiping.} Scores are normalized to 100. The recovery-data ablation excludes recovery demonstrations from SIM training. Bold indicates the best score in each column.}
\label{tab:tc_robustness}

\small
\renewcommand{\arraystretch}{1.15}
\setlength{\tabcolsep}{4pt}

\resizebox{\textwidth}{!}{
\begin{tabular}{@{}l*{5}{c}@{\hspace{14pt}}*{5}{c}@{}}
\toprule
& \multicolumn{5}{c}{\textbf{Gear assembly}}
& \multicolumn{5}{c}{\textbf{Vase wiping}} \\
\cmidrule(lr){2-6}\cmidrule(lr){7-11}
\textbf{Method}
& \textbf{Standard}
& \shortstack{\textbf{Contact}\\\textbf{perturbation}}
& \shortstack{\textbf{Visual}\\\textbf{perturbation}}
& \shortstack{\textbf{Unseen}\\\textbf{objects}}
& \shortstack{\textbf{Position}\\\textbf{generalization}}
& \textbf{Standard}
& \shortstack{\textbf{Contact}\\\textbf{perturbation}}
& \shortstack{\textbf{Visual}\\\textbf{perturbation}}
& \shortstack{\textbf{Unseen}\\\textbf{objects}}
& \shortstack{\textbf{Position}\\\textbf{generalization}} \\
\midrule
$\pi_{0.5}$~\cite{intelligence2025pi_}
& 40 & 15 & 30 & 25 & 30
& 29 & 10 & 26 & 25 & 25 \\
T-Rex~\cite{niu2026t}
& 45 & 15 & 40 & 30 & 30
& 43 & 16 & 37 & 29 & 28 \\
$N_0$-TWAM~\cite{team2026n_0}
& 35 & 0 & 35 & 30 & 25
& 67 & 25 & 60 & 54 & 54 \\
\midrule
w/o recovery data
& 70 & 45 & 60 & 60 & 50
& 72 & 35 & 66 & 62 & 60 \\
\textbf{TouchCompass (Ours)}
& \textbf{85} & \textbf{50} & \textbf{80} & \textbf{75} & \textbf{70}
& \textbf{85} & \textbf{58} & \textbf{77} & \textbf{70} & \textbf{72} \\
\bottomrule
\end{tabular}
}
\end{minipage}
\end{lrbox}

%% file: figures/case2.tex
\begin{figure}[!b]
    \centering
    \includegraphics[width=0.8\linewidth]{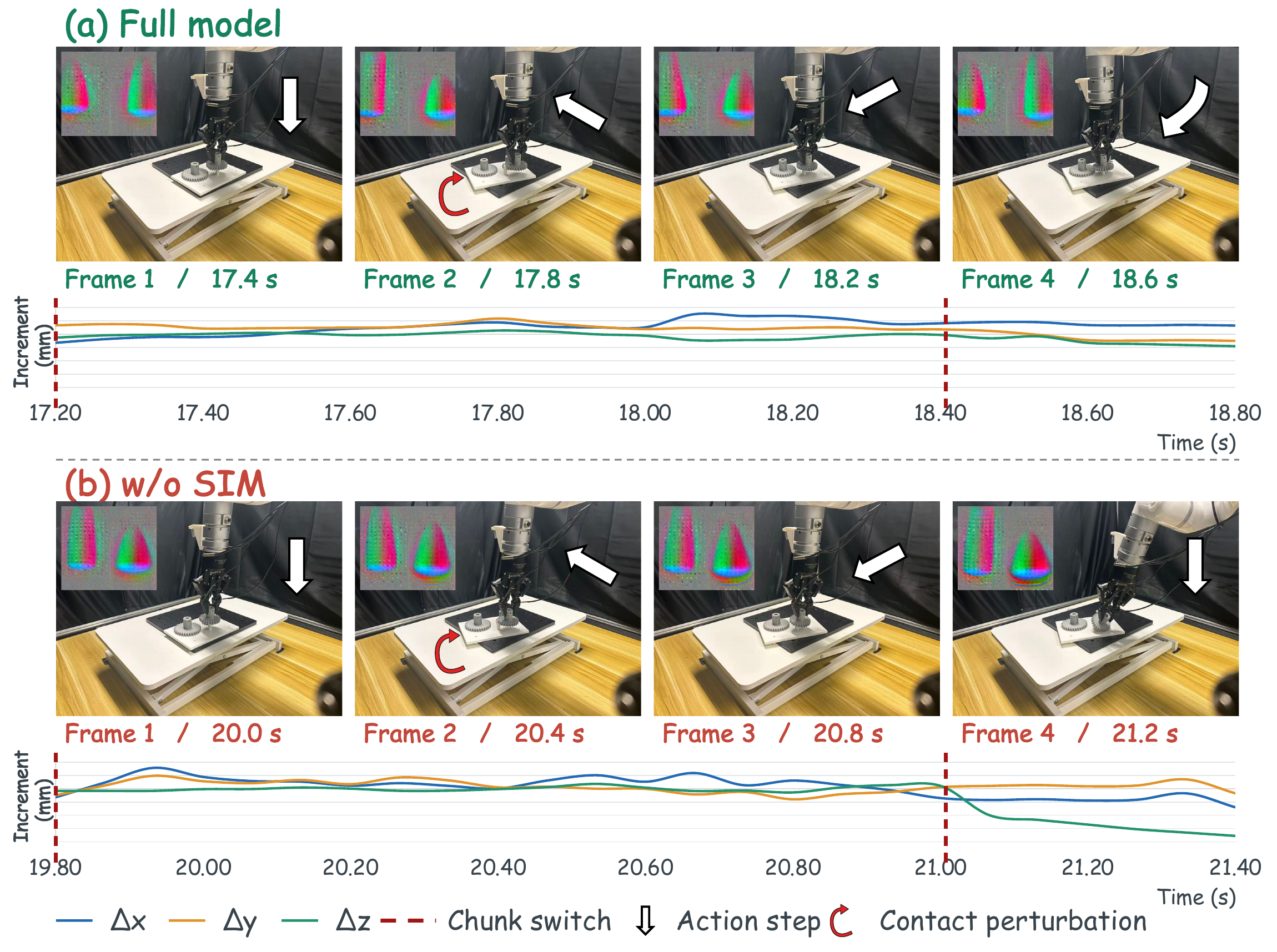}
    \caption{
\textbf{Gear assembly under a rotational perturbation.}
(a) TouchCompass and (b) w/o SIM, both with CRAC enabled.
Insets show tactile observations; curves show translational action increments.
Red dashed lines mark chunk switches.
}
    \label{fig:gear_perturbation}
\end{figure}

%% file: sec/6_conclusion.tex
\section{Conclusion}

We presented TouchAtlas, a vision-tactile-language-action dataset that covers within-task strategies, cross-task contact behaviors, and interaction outcomes including recovery and failure. We further proposed TouchCompass, a hierarchical visuo-tactile WAM paradigm that closes the tactile feedback loop at both the execution and prediction levels: live touch corrects current actions and is simultaneously streamed into the ongoing generation of the next chunk. In real-world contact-rich tasks, TouchCompass outperforms the baseline by $23$ points, remains robust to contact perturbations, and benefits further from TouchAtlas pretraining.

%% file: sec/X_suppl.tex
\clearpage
\appendix
\renewcommand{\theHtable}{supp.\arabic{table}}
\setcounter{topnumber}{5}
\setcounter{dbltopnumber}{2}
\setcounter{totalnumber}{10}
\renewcommand{\topfraction}{0.95}
\renewcommand{\dbltopfraction}{0.80}
\renewcommand{\textfraction}{0.15}
\renewcommand{\floatpagefraction}{0.7}
\renewcommand{\dblfloatpagefraction}{0.7}
\setlength{\textfloatsep}{12pt plus 2pt minus 2pt}
\setlength{\dbltextfloatsep}{12pt plus 2pt minus 2pt}
\setlength{\floatsep}{10pt plus 2pt minus 2pt}
\setlength{\dblfloatsep}{10pt plus 2pt minus 2pt}
\makeatletter
\setlength{\@fptop}{0pt}
\setlength{\@fpsep}{16pt}
\setlength{\@fpbot}{0pt plus 1fil}
\setlength{\@dblfptop}{0pt}
\setlength{\@dblfpsep}{16pt}
\setlength{\@dblfpbot}{0pt plus 1fil}
\makeatother
\begin{center}
\Large\bfseries Appendix
\end{center}

\section{TouchAtlas Dataset}
\label{sec:supp_dataset}

\subsection{Hardware and Data Collection}
\label{sec:supp_data_collection}
\paragraph{Data collection system.}
We developed a unified multimodal data collection system that can be operated by a single person and deployed it on two identically configured robotic platforms.
Each platform consists of a UFACTORY xArm 7 robot arm, a Robotiq 2F-85 gripper with Xense G1-WS tactile sensors mounted on both fingers, a wrist-mounted RealSense D435i camera, and an external RealSense D405 camera.
Both RGB-D cameras record RGB images only; depth data are not used.
Fig.~\ref{fig:supp_real_world_setup} illustrates the platform configuration and sensor placement, while Tab.~\ref{tab:supp_data_streams} summarizes the recorded data streams and their acquisition rates.

\paragraph{Teleoperation and recorded signals.}
Operators collect demonstrations through VR teleoperation and adjust the gripping force parameter of the Robotiq 2F-85 to regulate the gripping force after the fingers close onto an object.
The system records dual-view RGB images, fingertip tactile signals, robot motion trajectories, and both commanded and measured gripper positions.
Motion trajectories include joint angles and end-effector poses, while tactile data include images, meshes, deformations, and resultant force/torque outputs from both fingers.
The system also records six-axis wrist force/torque signals.

\paragraph{Asynchronous acquisition and temporal alignment.}
Each data stream is recorded asynchronously at its configured sampling or polling rate, with timestamps retained for subsequent cross-modal temporal alignment.
Visual and tactile streams are configured at 30\,Hz, while robot states and wrist force/torque signals are recorded at 120\,Hz.

\paragraph{Data screening and manual review.}
After collection, all trajectories undergo automated data checks, including timestamp validation, recording-rate checks, missing-frame and abnormal-interval detection, and cross-modal temporal alignment.
Preprocessing trims inactive segments before and after task execution while preserving meaningful pauses, sustained contact, and stable holding during the task.
We then manually spot-check the trajectories and review flagged samples to assess data completeness, cross-modal alignment, and demonstration content.

\par\vfill
\input{figures/supp_real_world_setup}
\clearpage
\input{tables/supp_data_streams}

\subsection{Task Taxonomy}
\label{sec:task_taxonomy}
\label{sec:supp_task_taxonomy}

TouchAtlas organizes 105 tasks into a three-level taxonomy:
five task families, 26 contact behavior groups, and individual tasks.
The five families are Handling, Assembly, Operating, Surfacework,
and Processing.
Within each family, tasks are grouped by their primary contact
behavior, with individual tasks covering different objects,
geometries, and interaction requirements.
Tab.~\ref{tab:task_taxonomy} lists the complete taxonomy.

\input{tables/supp_task_taxonomy}

\subsection{Diversity and Annotation}
\label{sec:diversity_annotation}
\label{sec:supp_annotation}

TouchAtlas captures diversity at three levels: interaction variations
within the same task, shared contact behaviors across different tasks,
and execution outcomes.
These dimensions capture how contact evolves under different operating
conditions, how contact behaviors transfer across task contexts,
and how executions succeed, recover, or fail.

\paragraph{Within-task interaction diversity.}
For each task, we collect demonstrations under different interaction
conditions.
Fig.~\ref{fig:within_task_diversity} illustrates five variations of
plug insertion: nominal execution, grasping along an edge, slipping
during manipulation, fast execution, and an abrupt increase in force
during insertion.
These demonstrations share the same task objective but differ in
grasp configuration, contact evolution, motion speed, and force application.
They therefore capture distinct interaction trajectories beyond
repeated executions of a single nominal strategy.

\input{figures/supp_within_task_diversity}

\paragraph{Cross-task contact diversity.}
Fig.~\ref{fig:cross_task_diversity} illustrates insertion with USB, two-pin and three-pin plugs, and HDMI connectors; rotation with a valve, light bulb, nut, key, and Rubik's cube; and pressing through stamping, battery installation, stapling, and button pressing.
These tasks share contact behaviors while differing in geometry, resistance, and motion constraints.

\input{figures/supp_cross_task_diversity}

\paragraph{Execution-outcome diversity.}
We retain four types of execution outcomes: success, recovery, partial success, and failure.
Success denotes task completion without a recovery episode, whereas recovery denotes successful completion after correcting an earlier execution error.
Recovery examples include the following three cases.
During cucumber peeling, the initial half of a stroke is too shallow to remove the peel, but the tool subsequently engages and begins peeling.
During cucumber slicing, an incorrectly angled first cut is followed by an angle adjustment that enables the slice to be cut off.
During HDMI insertion, an initially misaligned connector is reoriented and successfully inserted.

Partial success denotes execution that achieves part of the task objective but does not fully satisfy its completion criteria.
Examples include a snap-fit fastener that nearly engages but springs back because the final applied force is insufficient, a four-letter brush-writing task in which some letters are unclear due to contact loss or excessive force, and a USB drive that is aligned with the port and partially inserted but slips before full insertion.
Failure examples include crushing a potato chip and bursting a cherry tomato during transport, as well as toppling a Jenga tower through excessive side-to-side motion while extracting a block.
These trajectories preserve unsuccessful contact interactions alongside nominal and corrective behaviors.
Selected examples of recovery, partial success, and failure are shown in the demo video.

\paragraph{Collection protocol and annotations.}
Data collection follows a predefined standard operating procedure
(SOP) that specifies object attributes and target interaction
conditions for each demonstration.
Operators are instructed to follow these conditions to obtain
the intended coverage of interaction variations.
We use discrete annotations for five interaction attributes:
force level, slip, contact mode, speed, and stability.
Each trajectory additionally includes an outcome label
(success, recovery, partial success, or failure), a failure-cause
annotation where applicable, and a data-quality score from 1 to 5.
Object attributes are specified in the collection SOP and recorded
with the demonstrations.
The prescribed collection conditions are distinguished from
the observed execution outcomes, allowing unsuccessful and
corrective trajectories to be retained with their corresponding labels.

To facilitate reproducible research and support the development of visuo-tactile manipulation, we will publicly release the complete TouchAtlas dataset, including all 32,081 multimodal trajectories, fine-grained annotations, and associated metadata, together with the data processing and evaluation code upon publication.

\section{TouchCompass Implementation}
\label{sec:supp_implementation}

\subsection{Architecture Details}
\label{sec:architecture_details}
\label{sec:supp_architecture}

\paragraph{Visual and tactile representations.}
The model receives RGB images from wrist-mounted and external cameras, together with tactile images from both fingertips.
We use three-channel Difference images provided by the Xense SDK to represent tactile changes relative to the initial reference frame.
All four streams are converted to RGB, resized to $256\times256$, and normalized to $[-1,1]$.
Each stream is encoded separately using a frozen Wan2.2 TI2V VAE with shared weights and independently maintained temporal context.
The resulting latents are patchified and linearly projected into the corresponding modality branches.

\paragraph{Action representation.}
We use 10-dimensional actions comprising absolute end-effector target positions in meters, 6D rotations represented by the first two columns of the target rotation matrix, and gripper openings normalized to $[0,1]$.

\paragraph{WAM backbone and conditioning.}
The visual branch is initialized from Wan2.2 TI2V-5B, and the visual, tactile, and action branches each contain 30 Transformer layers.
Each layer performs cross-modal interaction through the asymmetric masked attention described in the main paper, followed by feature updates through branch-specific feed-forward networks.
Language conditions are extracted by a frozen umT5-XXL encoder and injected into the visual and action branches through separate cross-attention modules at each layer.
The tactile branch does not directly attend to text tokens.

\paragraph{Contact-Reactive Action Correction.}
CRAC receives the current tactile observations, predicted tactile latents aligned with the current feedback step, and the robot state.
Observed tactile images from both fingertips are encoded and aggregated into a 256-dimensional feature.
Predicted tactile latents from both fingertips are linearly projected into a 256-dimensional feature, while the robot state is encoded into another 256-dimensional feature through an MLP.
The three features are concatenated and passed through a fusion MLP with hidden widths of 512 and 256 and SiLU activations.
Two separate linear heads predict a 10-dimensional action residual $\Delta a_{k,i}$ and a gating vector $g_{k,i}$, with a Sigmoid activation constraining the gate to $[0,1]$.
The refined action is
\begin{equation}
\label{eq:supp_crac}
a^{\mathrm{ref}}_{k,i}
=
\hat{a}_{k,i}
+
g_{k,i}\odot\Delta a_{k,i}.
\end{equation}
CRAC updates action corrections at 30\,Hz, and the robot applies the latest available correction at each 15\,Hz control step.

\paragraph{Streaming Interaction Modulation.}
SIM aggregates observed tactile signals, predicted tactile signals, robot states, and CRAC-predicted action residuals over the latest $m$ tactile feedback steps into an interaction feature $e_{k,j}$.
The default window length and update stride are both four frames.
The temporal encoder consists of two causal Transformer layers with a hidden dimension of 512, a feed-forward dimension of 512, and four attention heads.
The output at the final position summarizes the window.
A 512-dimensional GRU then updates the recurrent hidden state $h_{k,j}$, which is mapped to four 512-dimensional Interaction State tokens $S_{k,j}$ through a linear projection, learnable slot embeddings, and LayerNorm.

Interaction State tokens are injected into future tactile and action features through separate cross-attention modules before the feed-forward networks in all 30 layers.
Denoising features provide queries, while the latest available Interaction State tokens provide keys and values.
These tokens are not injected into the visual branch or historical tokens.
Each layer and branch uses independent cross-attention parameters, with zero-initialized output projections.

\subsection{Training Details}
\label{sec:training_details}
\label{sec:supp_training}

We follow the three-stage training procedure described in Sec.~\ref{sec:tc_training}.
All demonstrations used in the three training stages, including the additional success and recovery demonstrations, are part of TouchAtlas.

\paragraph{Stage I: WAM training.}
We use 200 successful demonstrations per task from 20 tasks, including all eight evaluation tasks, yielding 4,000 demonstrations.
The WAM uses a 3.2\,s observation history to predict a 1.2\,s future chunk and is trained for 50,000 steps on 32 NVIDIA A100 GPUs with a per-GPU batch size of 8 (global batch size 256), using the multimodal flow matching objective in Eq.~\eqref{eq:tc_loss_fm}.
We use AdamW~\cite{loshchilov2017decoupled} throughout all three training stages.
In Stage I, pretrained and newly initialized parameters use peak learning rates of $2\times10^{-5}$ and $1\times10^{-4}$, respectively, with 2,000 warmup steps followed by cosine decay.

\paragraph{Stage II: CRAC training.}
Stage II uses a separate subset of TouchAtlas containing 100 successful and 100 recovery demonstrations per task across the same 20 tasks, yielding 4,000 demonstrations.
The trained WAM generates action and tactile predictions
on this separate demonstration set.
CRAC is trained to match its refined actions to temporally
aligned demonstrated actions using Eq.~\eqref{eq:tc_loss_crac}.
We freeze the WAM and train CRAC for 15,000 steps with a global batch size of 256 and a peak learning rate of $5\times10^{-5}$, using 500 warmup steps followed by cosine decay.

\paragraph{Stage III: SIM training.}
We freeze CRAC and jointly train SIM and the WAM for 10,000 steps
on consecutive chunk pairs from the success and recovery
demonstrations used in Stage II, using Eq.~\eqref{eq:tc_loss_sim}.
Recorded interactions are replayed in temporal order,
and each denoising step uses only the observation prefix
available by that step.
We use a global batch size of 256 chunk pairs.
The WAM parameter groups use half their Stage I peak learning rates, while SIM and its cross-attention modules use a peak learning rate of $1\times10^{-4}$.
All parameter groups use 500 warmup steps followed by cosine decay.

\section{Experimental Setup}
\label{sec:supp_experimental_setup}

\subsection{Tasks and Evaluation Protocol}
\label{sec:task_evaluation}
\label{sec:supp_evaluation_protocol}

We evaluate each method over 20 trials per task.
Five tasks use binary success criteria, while cucumber peeling,
vase wiping, and brush writing receive progress-based scores
from 0 to 5.
Binary-task results are reported as success percentages;
progress-based scores are averaged and multiplied by 20
to obtain scores on the same 0--100 scale.
All methods use the same evaluation criteria.
Dataset outcome annotations are separate from evaluation scores: partial completion may be labeled as partial success in TouchAtlas but counts as failure in binary-task evaluation.

\paragraph{Binary success criteria.}
\begin{itemize}
    \item \textbf{Gear assembly.}
    The gear must be fully seated on the shaft and mesh with
    both neighboring gears, such that rotating it drives both.

    \item \textbf{Fruit grasping.}
    All three fruits---a cherry tomato, a grape, and a blueberry---must
    be transferred from a plate to a bowl without damage.
    Any deformation or dropping during transfer counts as failure.
    Fruit sizes vary across trials.

    \item \textbf{USB insertion.}
    The USB drive must be fully inserted into the corresponding port.
    Partial insertion counts as failure.

    \item \textbf{Bottle uprighting.}
    The bottle must be placed fully upright within the designated
    target region.
    Trials fail if the bottle is not fully upright or is outside
    the target region.
    The amount of water in the bottle varies across trials.

    \item \textbf{Snap-fit assembly.}
    The fastener must be fully inserted into the slot and engage
    with an audible click.
    Incomplete insertion counts as failure.
\end{itemize}

\paragraph{Progress-based scoring.}
For cucumber peeling, vase wiping, and brush writing,
the score is proportional to the fraction of the task completed:
\begin{equation}
\label{eq:supp_progress_score}
s = 5 \times
\frac{\text{completed task amount}}{\text{total required task amount}}.
\end{equation}
Progress is measured by the peeled length for cucumber peeling, the erased length of a dense curve drawn on the vase for vase wiping, and the fraction of the prescribed writing trajectory completed with visible ink traces for brush writing.
Trials that fail before completion still receive credit
for the progress achieved before failure.

\subsection{Baseline Implementation}
\label{sec:baseline_implementation}
\label{sec:supp_baselines}

\paragraph{Training data.}
All baselines use the same 20-task demonstration pool as
TouchCompass, comprising 300 successful and 100 recovery
demonstrations per task, for a total of 8,000 demonstrations.

\paragraph{Implementation protocol.}
For baselines with publicly available checkpoints, we initialize from these weights; otherwise, we use the pretrained weights of their underlying backbone models.
We fine-tune all parameters designated as trainable in the original implementations.
We match tactile inputs to the signal types required by each method using the tactile streams collected in TouchAtlas.
Methods using a single camera view receive wrist-camera images.
Methods originally developed for dexterous hands are adapted to our two-finger tactile sensor layout and gripper action space.
Inference configurations follow the respective papers and released implementations.

\paragraph{$\pi_{0.5}$ with tactile input.}
We augment $\pi_{0.5}$ with tactile observations from both fingertips.
Tactile images are encoded using the same frozen Wan2.2 TI2V VAE
as TouchCompass.
The resulting tactile tokens are projected to the VLM token
embedding dimension and provided to the VLM alongside visual
and language tokens.
No additional expert branch is introduced.

\subsection{Perturbation and Generalization Settings}
\label{sec:perturbation_settings}
\label{sec:supp_perturbation_settings}

We evaluate contact perturbations, visual perturbations,
unseen objects, and initial-position variations on gear assembly
and vase wiping.
Fig.~\ref{fig:perturbation_settings} illustrates the first
three settings.
Evaluation criteria remain the same as in
Sec.~\ref{sec:task_evaluation}.

\paragraph{Contact perturbations.}
For gear assembly, we rotate the base plate by an angle between $-25^\circ$ and $+25^\circ$ as the gear first makes contact with it.
For vase wiping, we lower the table by 20\,mm or raise it by 10\,mm midway through wiping, thereby vertically displacing the vase and changing the contact geometry.

\paragraph{Visual perturbations.}
We place a multicolored light projector above the workspace
to cast numerous colored light spots onto the tabletop,
altering the visual appearance during manipulation.

\paragraph{Unseen objects.}
For gear assembly, we replace the original gear with a black gear.
For vase wiping, we replace the wiping tool with a board eraser
whose shape and color differ from those used during training.

\paragraph{Initial-position variations.}
We vary the initial object positions to evaluate generalization
across spatial configurations.

\input{figures/supp_perturbation_settings}

\subsection{Evaluation Metrics and Statistical Analysis}
\label{sec:evaluation_metrics}
\label{sec:supp_metrics}

\paragraph{Motion continuity.}
We evaluate motion continuity using end-effector target positions
issued to the robot at 15\,Hz.
Let $\mathbf{p}_t$ denote the target position in millimeters
and $\Delta t=1/15$\,s.
Boundary jump measures the positional change across consecutive
action chunks:
\begin{equation}
\label{eq:supp_boundary_jump}
J_{\mathrm{boundary}}
=
\frac{1}{|\mathcal{B}|}
\sum_{t\in\mathcal{B}}
\|\mathbf{p}_{t}-\mathbf{p}_{t-1}\|_2,
\end{equation}
where $\mathcal{B}$ contains the first control step of each
chunk following the initial chunk.
RMS jerk measures the root mean square magnitude of the
third-order finite difference:
\begin{equation}
\label{eq:supp_rms_jerk}
\begin{aligned}
\mathbf{j}_t &=
\frac{
\mathbf{p}_{t+3}-3\mathbf{p}_{t+2}
+3\mathbf{p}_{t+1}-\mathbf{p}_{t}
}{\Delta t^3},\\
J_{\mathrm{RMS}}
&=
\sqrt{\frac{1}{N-3}
\sum_{t=1}^{N-3}\|\mathbf{j}_t\|_2^2},
\end{aligned}
\end{equation}
where $N$ is the number of control steps in a rollout.
Boundary jump and RMS jerk are reported in mm and
$\mathrm{mm/s^3}$, respectively.

\paragraph{Tactile prediction quality.}
We compare VAE-decoded tactile predictions with temporally
aligned observations from real-robot rollouts.
Both predicted and observed images are normalized to $[0,1]$.
We report mean absolute error (MAE) over all pixels and channels
and structural similarity (SSIM)~\cite{wang2004image} with a data range of 1.
Scores are averaged across both fingertips and aligned frames
within each rollout, followed by averaging across rollouts.
For both motion continuity and tactile prediction quality,
we compare SIM enabled and disabled with CRAC retained
on gear assembly and vase wiping, and average the two
task-level results equally.

\paragraph{Statistical analysis.}
We compare TouchCompass with the strongest baseline,
$N_0$-TWAM, using 20 independent trials per method and task.
All trial scores are normalized to a 0--100 scale.
We report 95\% Wilson confidence intervals for binary tasks
and percentile bootstrap confidence intervals for
progress-based tasks.
For the eight-task mean and the between-method difference,
we independently resample trials within each method and task,
then average the eight task scores with equal weights.
We use 10,000 bootstrap replicates with random seed 42.
These intervals quantify evaluation uncertainty for the
fixed eight tasks and trained models, excluding variation
across training runs.

For task-level comparisons, we use two-sided Fisher's exact
tests for binary outcomes and two-sided exact permutation
tests with the mean difference as the statistic for
progress-based scores.
We apply Holm correction jointly to the eight task-level
tests, with a significance threshold of 0.05.

\section{Additional Results and Analysis}
\label{sec:additional_results}
\label{sec:supp_additional_results}

\subsection{Detailed Ablation Studies}
\label{sec:detailed_ablations}
\label{sec:supp_ablations}

\paragraph{SIM and CRAC ablation protocol.}
The ablations in Tabs.~\ref{tab:tc_modules} and~\ref{tab:tc_jitter} use the same fully trained checkpoint and modify only inference.
Without SIM, we disable the Interaction State cross-attention outputs in the WAM.
Without CRAC action correction, the robot executes the nominal WAM actions; CRAC still computes residuals for SIM, but these residuals are not applied to the executed actions.
When both are disabled, the robot executes nominal actions without Interaction State modulation.
These interventions assess the role of feedback in the trained system.
To account for potential training--inference mismatch, we additionally evaluate the training controls described below.

\paragraph{Training controls for SIM.}
We evaluate two additional variants, both retaining the same frozen Stage~II CRAC with action correction enabled.
The \emph{w/o Stage~III} variant combines the Stage~I WAM checkpoint with Stage~II CRAC, without Stage~III training or SIM.
The \emph{training-matched w/o SIM} variant starts from the same Stage~I WAM checkpoint and undergoes 10,000 Stage~III training steps without Interaction State cross-attention.
It uses the same training data, consecutive-chunk pairing, context construction $c_{k+1}$ in Eq.~\eqref{eq:tc_context}, global batch size, WAM learning rates, and learning-rate schedule as the full model.
The visual, tactile, and action prediction objectives are retained, while SIM is absent during both training and inference.
All variants use the same asynchronous execution protocol.

Tabs.~\ref{tab:supp_sim_training} and~\ref{tab:supp_sim_training_metrics} report the corresponding task scores, motion continuity, and tactile prediction quality.
Training without SIM increases the four-task mean from 39.25 to 43.00, which is numerically close to 41.75 obtained by disabling SIM only at inference.
The full model achieves 70.50, exceeding the training-matched no-SIM variant by 27.50 points.
It also achieves lower boundary jump, RMS jerk, and tactile MAE, together with higher SSIM.
These results support the benefits of SIM beyond additional Stage~III training and suggest that the observed gains cannot be explained solely by training--inference mismatch.

\begin{table}[!t]
\centering
\begin{minipage}[t]{0.48\textwidth}
\vspace{0pt}
\input{tables/supp_sim_training}
\end{minipage}\hfill
\begin{minipage}[t]{0.48\textwidth}
\vspace{0pt}
\input{tables/supp_sim_training_metrics}
\end{minipage}
\end{table}

\paragraph{Fixed Interaction State.}
The \emph{Fixed SIM} setting in the main paper and \emph{Initial feedback only} setting here refer to the same intervention.
At the start of each next-chunk generation, we obtain an initial Interaction State from the interaction history available at that time.
This state is held fixed throughout all five denoising steps, without incorporating subsequent feedback.
CRAC continues to update and apply action corrections during execution.

\paragraph{Predicted and observed touch.}
We examine future tactile prediction and observed tactile input through two interventions (Tab.~\ref{tab:tc_touch}).
For \emph{w/o future touch prediction}, we train a variant without future tactile prediction or its associated loss.
The predicted-tactile inputs to CRAC and SIM are removed, and the affected modules are trained under this configuration; observed tactile inputs remain available.
For \emph{w/o observed touch}, we use the fully trained model and replace observed tactile images with all-zero images before encoding throughout each rollout, including those supplied to the WAM history, CRAC, and SIM.
Masking is applied from initialization so that neither cached features nor recurrent states retain unmasked tactile observations.
Visual inputs, robot states, and model-predicted tactile signals remain available.

Removing future tactile prediction reduces the four-task mean from 70.50 to 34.25, with the largest drop on gear assembly (85 to 30).
Masking observed touch reduces the mean to 35.50.
These results support the importance of both predicting tactile consequences and incorporating observed tactile feedback.

\paragraph{Interaction State update interval.}
We vary the interval between SIM updates on gear assembly
(Tab.~\ref{tab:tc_interval}).
All settings use the same fully trained checkpoint and differ only in the inference-time feedback schedule.
We vary only the update stride while keeping the temporal window length fixed at four tactile frames.
Streaming updates every 2, 4, 8, and 16 tactile frames
correspond to periods of approximately 67, 133, 267,
and 533\,ms, respectively.
All streaming settings achieve scores of 75--85,
compared with 50 without SIM and 40 with initial feedback only.
Updating every four frames achieves the highest observed
score of 85 and is used as the default setting.

We also report the number of effective Interaction States
per chunk, defined as distinct states consumed by at least
one denoising step and averaged across chunks.
Updates every two and four frames both yield five effective
states under the five-step denoising schedule, whereas
eight- and sixteen-frame intervals yield four and two.
Thus, more frequent SIM updates do not necessarily increase
the number of distinct states used during generation.
For the trained streaming model, all tested streaming schedules outperform disabling SIM or retaining only the initial feedback.

\begin{table}[!t]
\centering
\begin{minipage}[t]{0.48\textwidth}
\vspace{0pt}
\input{tables/ablation_tactile}
\end{minipage}\hfill
\begin{minipage}[t]{0.48\textwidth}
\vspace{0pt}
\input{tables/ablation_interval}
\end{minipage}
\end{table}

\input{tables/supp_statistical_results}
\raggedbottom
\subsection{Effect of Training Data}
\label{sec:training_data}
\label{sec:supp_training_data}

\paragraph{TouchAtlas pretraining.}
For the pretrained variant, we first train only the WAM
backbone on all trajectories from all 105 tasks in
TouchAtlas for five epochs.
We then follow the three-stage training procedure in
Sec.~\ref{sec:training_details}.
The default variant follows the same procedure without
this additional pretraining.
This comparison evaluates the benefit of broader
multimodal experience before downstream training.

\paragraph{Recovery demonstrations.}
To assess the contribution of recovery data during SIM training, we replace the 100 recovery demonstrations per task in Stage III with 100 additionally collected successful demonstrations.
Stage III therefore uses 200 successful demonstrations per task, preserving the demonstration count of the default setting.
Stages I and II remain unchanged, and CRAC remains frozen during Stage III.
This comparison evaluates the contribution of recovery examples to training SIM jointly with the WAM.

\subsection{Statistical Results}
\label{sec:statistical_results}
\label{sec:supp_statistical_results}

TouchCompass achieves an eight-task mean score of 73.75
(95\% CI: [67.88, 79.50]), compared with 50.75
([44.13, 57.25]) for $N_0$-TWAM.
The mean improvement is 23.00 points, with a stratified
bootstrap 95\% confidence interval of [14.25, 31.75].
This interval lies entirely above zero, supporting improved
average performance on the evaluated tasks.
As shown in Tab.~\ref{tab:statistical_results} and Fig.~\ref{fig:supp_statistical_results},
improvements on gear assembly, cucumber peeling, and
brush writing remain statistically significant after
Holm correction.
The remaining task-level comparisons do not reach the
corrected significance threshold; this does not establish
equivalence between the methods.

\input{figures/supp_statistical_results}

\subsection{Qualitative Results and Case Studies}
\label{sec:qualitative_results}
\label{sec:supp_qualitative_results}

\paragraph{Representative task executions.}
Fig.~\ref{fig:representative_rollouts} presents representative
TouchCompass rollouts on all eight evaluation tasks.
The sequences illustrate the progression from initial
interaction to task completion, covering precise assembly,
delicate object handling, sustained surface contact,
and tool-mediated manipulation.
Full execution videos are provided in the demo video.

\paragraph{Multimodal prediction examples.}
Fig.~\ref{fig:prediction_examples} compares predicted
visual and tactile observations with temporally aligned
real observations on several additional tasks.
Predictions are decoded into image space using the VAE
decoder and displayed at matching future timestamps.
These examples complement the quantitative evaluation
by showing predicted scene evolution and fingertip
contact patterns alongside their observed counterparts.

\clearpage
\input{figures/supp_representative_rollouts}
\input{figures/supp_prediction_examples}

\paragraph{Effect of SIM on prediction and motion.}
Fig.~\ref{fig:sim_prediction_motion} compares tactile prediction
quality and action trajectories with SIM enabled and disabled,
while retaining CRAC in both settings.
We compare VAE-decoded tactile predictions against shared ground truth under open-loop replay of the same recorded interactions, and show end-effector target trajectories from separate real-robot rollouts with chunk boundaries marked.
These visualizations complement the quantitative metrics
by illustrating tactile prediction errors and motion
continuity across chunk transitions.

\input{figures/supp_sim_prediction_motion}

\paragraph{Recovery from a table-height perturbation.}
Fig.~\ref{fig:vase_recovery} presents a vase-wiping rollout in which lowering the table midway through execution vertically displaces the vase relative to the ongoing wiping trajectory.
The sequence shows the interaction before the perturbation,
the resulting contact change, the subsequent motion adjustment,
and the resumption of wiping.
During this process, CRAC refines the executing actions
while SIM supplies updated interaction information to
the generation of the next chunk.
This case illustrates recovery during sustained surface
contact, complementing the gear-assembly case in the main paper.

\input{figures/supp_vase_recovery}

\section{Demo Video}
\label{sec:supp_video}

The demo video first presents TouchCompass through executions of all eight evaluation tasks, visual and tactile predictions, comparisons with and without SIM under contact perturbations, motion continuity comparisons, and robustness and generalization examples.
CRAC remains enabled in both settings for the SIM comparisons.
The video then illustrates TouchAtlas's diversity in within-task strategies, cross-task contact behaviors, and interaction outcomes, including failure, partial success, and recovery.
Playback speeds are indicated where adjusted.

%% file: figures/supp_real_world_setup.tex
\begin{center}
\begin{minipage}{\textwidth}
    \captionsetup{type=figure}
    \centering
    \includegraphics[width=0.75\textwidth,trim=0 54bp 0 0,clip]{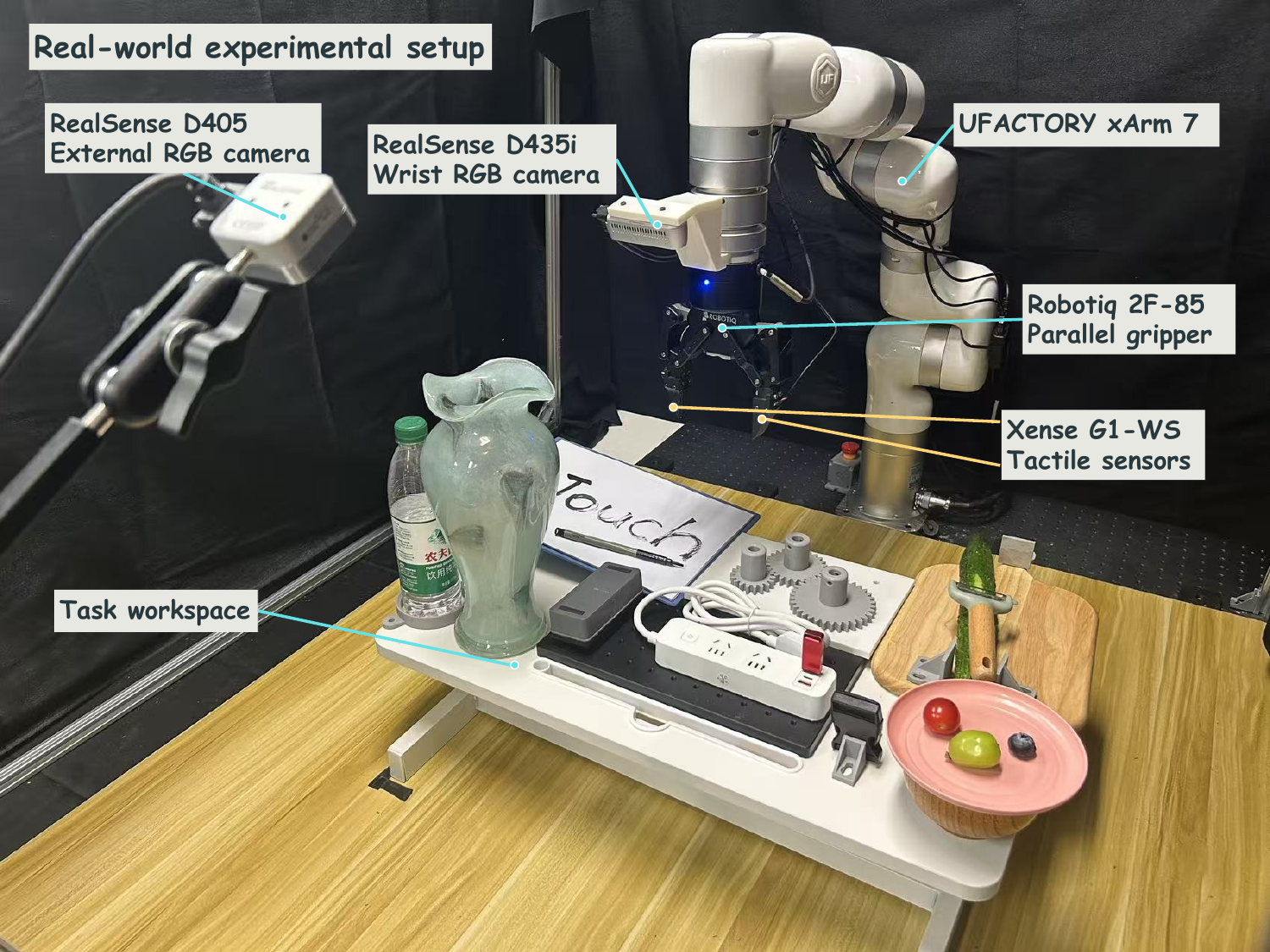}
    \caption{
    \textbf{Real-world platform configuration and sensor placement.}
    The platform includes a UFACTORY xArm 7 robot arm, a Robotiq 2F-85 gripper with Xense G1-WS tactile sensors on both fingers, a wrist-mounted RealSense D435i camera, and an external RealSense D405 camera.
    Both cameras record RGB images only.
    }
    \label{fig:supp_real_world_setup}
\end{minipage}
\end{center}

%% file: tables/supp_data_streams.tex
\begin{center}
\begin{minipage}{\textwidth}
\captionsetup{type=table}
\centering
\caption{\textbf{Recorded data streams and configured acquisition rates.}}
\label{tab:supp_data_streams}
\small
\renewcommand{\arraystretch}{1.15}
\setlength{\tabcolsep}{5pt}
\begin{tabularx}{\textwidth}{@{}>{\raggedright\arraybackslash}p{0.25\textwidth}>{\raggedright\arraybackslash}X>{\raggedright\arraybackslash}p{0.25\textwidth}@{}}
\toprule
\textbf{Device / data stream} & \textbf{Resolution or per-frame content} & \textbf{Configured rate} \\
\midrule
Wrist RealSense D435i & RGB \(640 \times 480\); depth not recorded & 30\,Hz \\
External RealSense D405 & RGB \(640 \times 480\); depth not recorded & 30\,Hz \\
Dual-finger Xense tactile images & Raw/diff images per finger: \(400 \times 700\), 3 channels & 30\,Hz \\
xArm motion states & 7 joint angles and a 6D TCP pose & 120\,Hz \\
Wrist six-axis force/torque & 3D force and 3D torque, in N and N\,m & 120\,Hz \\
Robotiq gripper positions & Commanded/measured positions; raw range 0--255 & 120\,Hz \\
\bottomrule
\end{tabularx}
\end{minipage}
\end{center}

%% file: tables/supp_task_taxonomy.tex
\begin{center}
\begin{minipage}{\textwidth}
\captionsetup{type=table}
\centering
\caption{\textbf{Task taxonomy of TouchAtlas:} 105 tasks across five families
and 26 contact behavior groups.}
\label{tab:task_taxonomy}
\scriptsize
\setlength{\tabcolsep}{4pt}
\renewcommand{\arraystretch}{1.12}
\begin{tabular}{
    @{}
    >{\raggedright\arraybackslash}p{0.18\textwidth}
    >{\raggedright\arraybackslash}p{\dimexpr0.78\textwidth-4\tabcolsep\relax}
    >{\centering\arraybackslash}p{0.04\textwidth}
    @{}
}
\toprule
\textbf{Contact behavior} & \textbf{Tasks} & \textbf{\#} \\
\midrule

\rowcolor{black!6}
\multicolumn{2}{l}{\textbf{Handling}} & \textbf{27} \\

Gentle grasping &
Grasp red/blue/purple sponge balls, dumplings, cherry tomatoes,
grapes, potato chips, or eggs; sequentially grasp assorted fruits
(grapes, cherry tomatoes, blueberries).
& 9 \\

Regular grasping &
Grasp apples, bananas, mangoes, or oranges;
pick and drop square/triangular/cylindrical blocks into wide openings.
& 7 \\

Single-item extraction &
Remove one cup from a stack, one card from a deck,
or one block from a Jenga tower.
& 3 \\

Reorientation &
Stand an inverted bottle upright; reorient a horizontal test tube
using a rack; flip a bowl upright; orient a spoon handle on a table.
& 4 \\

Placement &
Hang a towel on a hook; place a flower in a vase,
chopsticks on a rest, or a non-latching lid on a pot.
& 4 \\

\rowcolor{black!6}
\multicolumn{2}{l}{\textbf{Assembly}} & \textbf{32} \\

Peg-in-hole insertion &
Insert cylindrical/rectangular/triangular pegs;
place a small test tube, insert a test tube at an angle,
or sequentially place two test tubes.
& 6 \\

Shaft fitting &
Fit a bearing onto a shaft; fit a gear onto a shaft and rotate it
into engagement.
& 2 \\

Connector insertion &
Insert two-pin/three-pin plugs, Ethernet connectors,
USB drives, HDMI connectors, or wiring harness terminals.
& 6 \\

Press fitting and snapping &
Install a battery; engage a snap-fit fastener;
press blocks together; secure a pen cap; insert a rubber stopper.
& 5 \\

Threading and routing &
Thread a cable through a flexible tube;
route a cable around posts and through slots before connecting it.
& 2 \\

Screwing and unscrewing &
Screw in a light bulb; screw on a metal nut;
tighten a plastic nut with one fingertip; unscrew a bottle cap.
& 4 \\

Extraction &
Pull out a rubber stopper; extract a locating pin axially;
unplug a USB drive from a fixed port.
& 3 \\

Peeling &
Lift plastic wrap; separate a hook-and-loop fastener;
peel a label from its backing; remove masking tape from a board.
& 4 \\

\rowcolor{black!6}
\multicolumn{2}{l}{\textbf{Operating}} & \textbf{15} \\

Pressing &
Press a button; apply a stamp; staple sheets;
squeeze a clip open and release it to clamp an object.
& 4 \\

Pulling &
Pull up a lever; open a drawer; unzip a zipper.
& 3 \\

Guided sliding &
Move a slider along a rail; swipe a card through a slot;
slide a window panel; guide a knob through a curved maze groove.
& 4 \\

Rotational adjustment &
Open a valve; turn a key to unlock a lock;
twist a Rubik's cube; turn a dimmer knob.
& 4 \\

\rowcolor{black!6}
\multicolumn{2}{l}{\textbf{Surfacework}} & \textbf{13} \\

Planar wiping &
Erase a whiteboard; squeegee foam from glass;
erase pencil marks from paper.
& 3 \\

Curved-surface wiping &
Wipe large/white/green vases; sponge the inside of a plate.
& 4 \\

Writing and tracing &
Write with a calligraphy brush; cover lines with correction tape;
trace a printed S-shaped line with a highlighter.
& 3 \\

Rolling &
Roll paint onto a designated area; press film onto a board
with a roller; remove paper scraps from fabric with a lint roller.
& 3 \\

\rowcolor{black!6}
\multicolumn{2}{l}{\textbf{Processing}} & \textbf{18} \\

Slicing &
Slice cucumbers, carrots, eggplants, yams, or zucchinis.
& 5 \\

Peeling &
Peel cucumbers, carrots, eggplants, yams, or zucchinis.
& 5 \\

Grinding and stirring &
Crush a tablet with a pestle; stir liquid with a glass rod;
mix two colored viscous pastes with a stirring rod.
& 3 \\

Squeezing &
Transfer liquid with a bulb dropper;
squeeze a water bottle to water a plant.
& 2 \\

Pouring &
Pour mung beans between cups; pour water to a marked level;
pour metal washers into a tray.
& 3 \\

\midrule
\textbf{Total} & \textbf{5 families / 26 contact behaviors} & \textbf{105} \\
\bottomrule
\end{tabular}
\end{minipage}
\end{center}

%% file: figures/supp_within_task_diversity.tex
\begin{figure}[t]
    \centering
    \includegraphics[width=\textwidth,pagebox=cropbox,trim=0 0 0 32bp,clip]{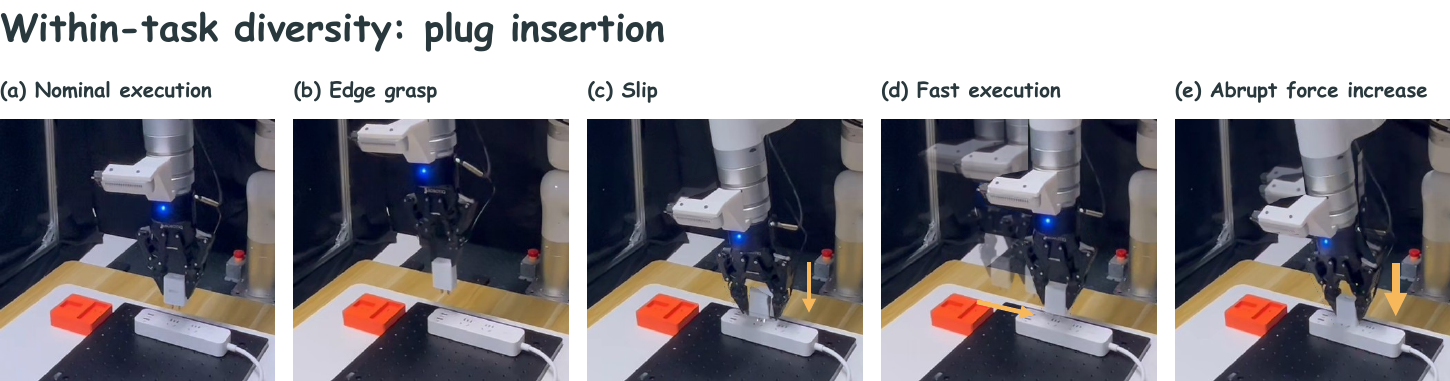}
    \caption{
    \textbf{Within-task interaction diversity.}
    Five demonstrations of plug insertion with different grasp,
    slip, speed, and force conditions.
    }
    \label{fig:within_task_diversity}
\end{figure}

%% file: figures/supp_cross_task_diversity.tex
\begin{figure}[t]
    \centering
    \includegraphics[width=\textwidth,pagebox=cropbox,trim=0 0 0 64bp,clip]{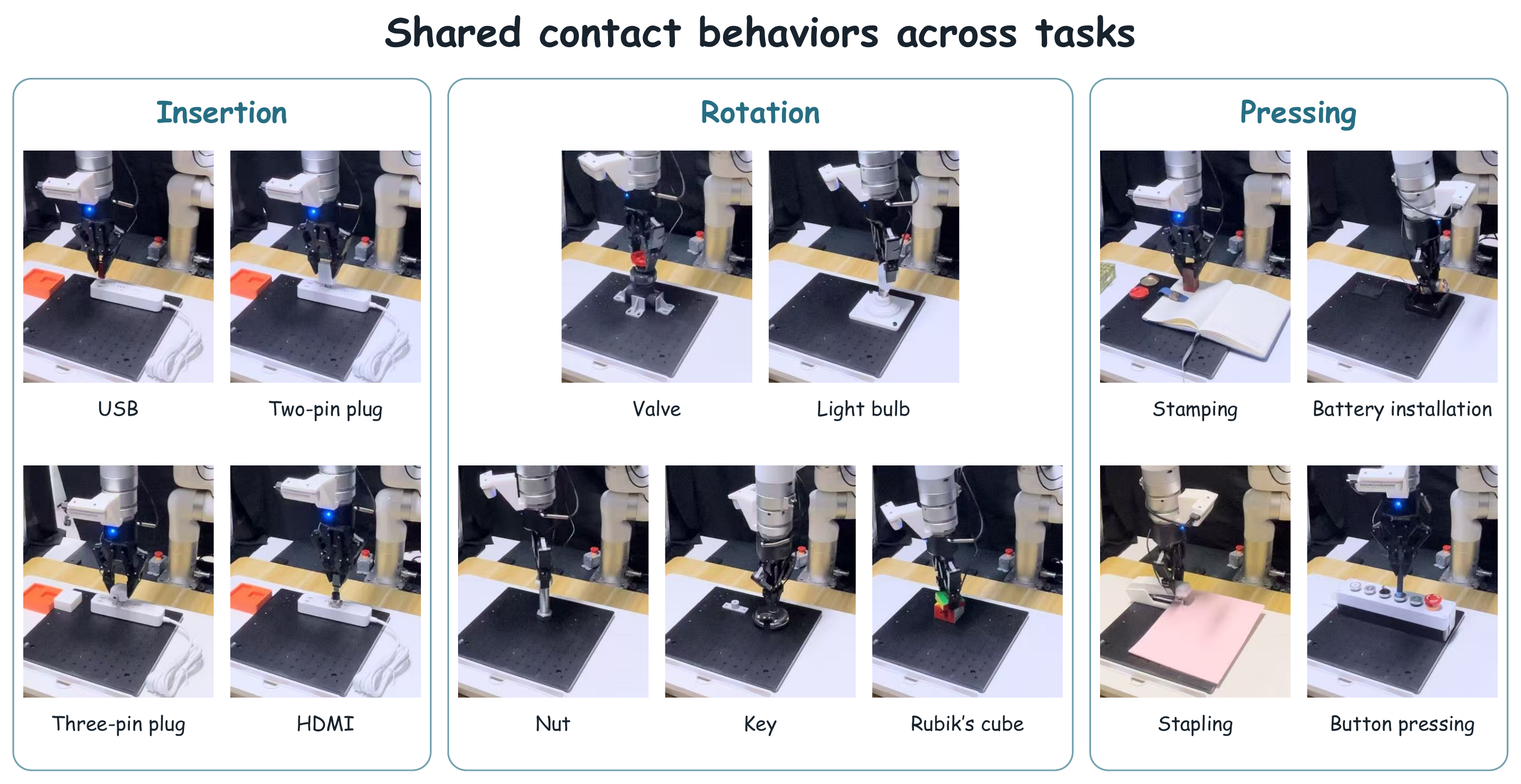}
    \caption{
    \textbf{Cross-task contact diversity.}
    Pressing, insertion, and rotation occur across tasks with
    different objects, geometries, and mechanical constraints.
    }
    \label{fig:cross_task_diversity}
\end{figure}

%% file: figures/supp_perturbation_settings.tex
\begin{figure}[t]
    \centering
    \includegraphics[width=\textwidth,pagebox=cropbox]{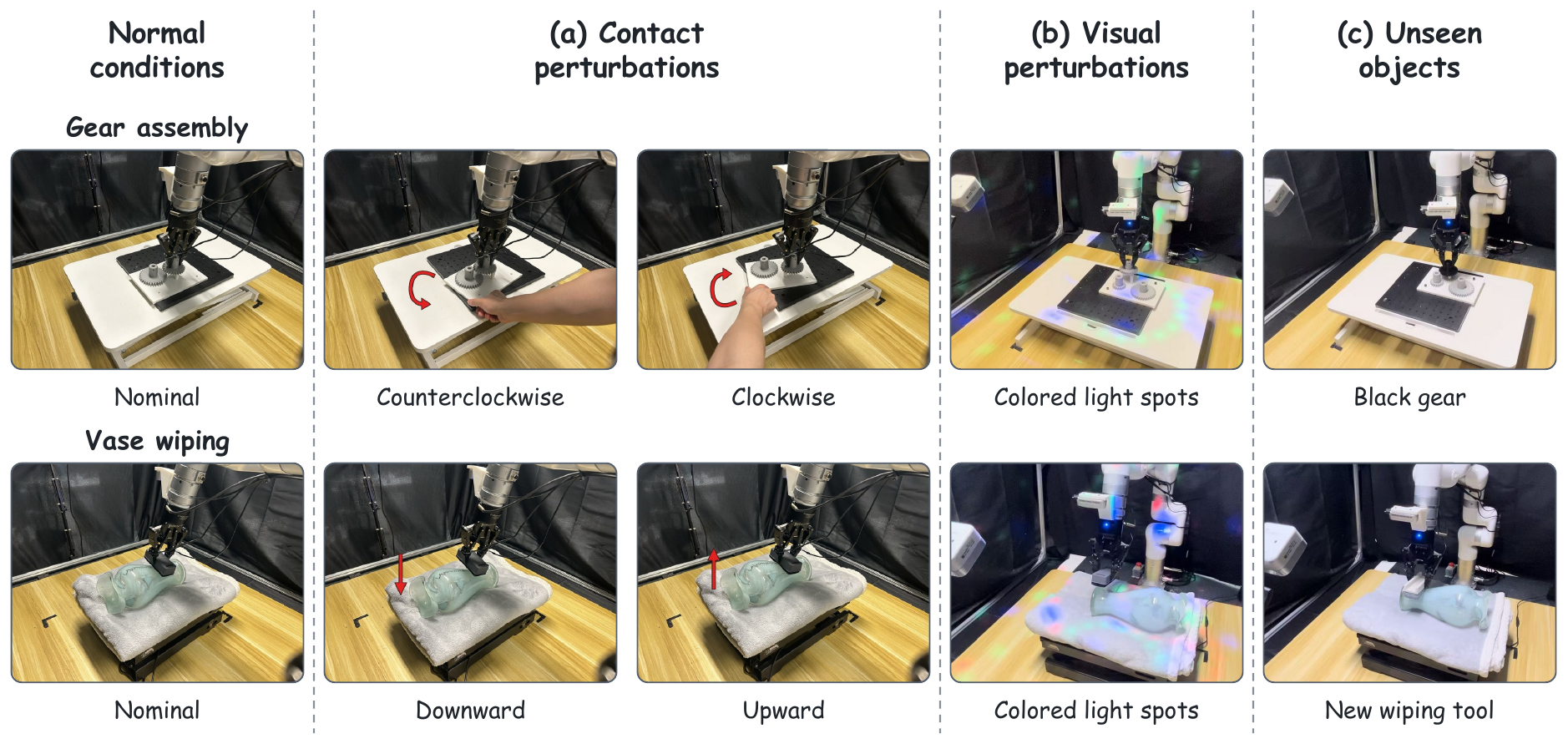}
    \caption{
    \textbf{Perturbation and generalization settings.}
    Contact perturbations involve rotating the base plate
    at initial contact during gear assembly and raising or lowering
    the table to vertically displace the vase midway through wiping.
    Visual perturbations introduce colored light spots
    from an overhead projector.
    Unseen-object tests use a black gear and a wiping tool
    with a different shape and color.
    }
    \label{fig:perturbation_settings}
\end{figure}

%% file: tables/supp_sim_training.tex
\begingroup
\captionsetup{type=table}
\centering
\small
\setlength{\tabcolsep}{5pt}
\caption{\textbf{Training controls for SIM.}
CRAC action correction is enabled in all settings.
Scores follow the four-task evaluation protocol of Tab.~\ref{tab:tc_modules}.
SIM disabled at inference uses the fully trained checkpoint.}
\label{tab:supp_sim_training}
\resizebox{\linewidth}{!}{%
\begin{tabular}{lccccc}
\toprule
\textbf{Setting} & \textbf{Gear} & \textbf{Vase} & \textbf{Brush} & \textbf{Bottle} & \textbf{Avg.}$\uparrow$ \\
\midrule
w/o Stage III & 45 & 51 & 16 & 45 & 39.25 \\
Training-matched w/o SIM & 50 & 58 & 19 & 45 & 43.00 \\
SIM disabled at inference & 50 & 55 & 17 & 45 & 41.75 \\
\textbf{Full model} & \textbf{85} & \textbf{85} & \textbf{52} & \textbf{60} & \textbf{70.50} \\
\bottomrule
\end{tabular}%
}
\endgroup

%% file: tables/supp_sim_training_metrics.tex
\begingroup
\captionsetup{type=table}
\centering
\small
\setlength{\tabcolsep}{5pt}
\caption{\textbf{Motion continuity and tactile prediction under training controls.}
CRAC action correction is enabled in all settings.
Metrics follow Tab.~\ref{tab:tc_jitter} and are averaged equally over gear assembly and vase wiping.
Boundary jump is measured in mm and RMS jerk in mm/s$^3$.}
\label{tab:supp_sim_training_metrics}
\resizebox{\linewidth}{!}{%
\begin{tabular}{lcccc}
\toprule
\textbf{Setting} & \textbf{Boundary jump}$\downarrow$ & \textbf{RMS jerk}$\downarrow$ & \textbf{MAE}$\downarrow$ & \textbf{SSIM}$\uparrow$ \\
\midrule
w/o Stage III & 6.437 & 62,921.50 & 0.03739 & 0.79827 \\
Training-matched w/o SIM & 5.604 & 49,361.03 & 0.03397 & 0.82518 \\
SIM disabled at inference & 5.391 & 47,380.54 & 0.03433 & 0.81866 \\
\textbf{Full model} & \textbf{1.079} & \textbf{6,411.76} & \textbf{0.02602} & \textbf{0.89147} \\
\bottomrule
\end{tabular}%
}
\endgroup

%% file: tables/ablation_tactile.tex
\begingroup
\captionsetup{type=table}
\centering
\caption{\textbf{Contributions of predicted and observed touch.} The prediction ablation changes training. Observed touch is masked at inference in the second row.}
\label{tab:tc_touch}

\small
\renewcommand{\arraystretch}{1.15}
\setlength{\tabcolsep}{4pt}

\resizebox{\linewidth}{!}{
\begin{tabular}{@{}cccccc@{}}
\toprule
\textbf{Setting}
& \textbf{Gear}
& \textbf{Vase}
& \textbf{Brush}
& \textbf{Bottle}
& \textbf{Avg.} $\uparrow$ \\
\midrule
w/o future touch prediction
& 30 & 48 & 29 & 30 & 34.25 \\
w/o observed touch
& 35 & 42 & 15 & 50 & 35.50 \\
\midrule
\textbf{Full model}
& \textbf{85}
& \textbf{85}
& \textbf{52}
& \textbf{60}
& \textbf{70.50} \\
\bottomrule
\end{tabular}
}
\endgroup

%% file: tables/ablation_interval.tex
\begingroup
\captionsetup{type=table}
\centering
\caption{\textbf{SIM update interval on gear assembly.} Effective states count distinct interaction states consumed by at least one denoising step, averaged across chunks.}
\label{tab:tc_interval}

\small
\renewcommand{\arraystretch}{1.15}
\setlength{\tabcolsep}{4pt}

\resizebox{\linewidth}{!}{
\begin{tabular}{@{}ccccc@{}}
\toprule
\textbf{Setting}
& \shortstack{\textbf{Interval}\\(frames)}
& \shortstack{\textbf{Period}\\(ms)}
& \shortstack{\textbf{Effective states}\\\textbf{per chunk}}
& \textbf{Gear} $\uparrow$ \\
\midrule
w/o SIM              & -- & --  & 0 & 50 \\
Initial feedback only & -- & --  & 1 & 40 \\
\midrule
Streaming            & 2  & 67  & 5 & 80 \\
\textbf{Streaming} & \textbf{4} & \textbf{133} & \textbf{5} & \textbf{85} \\
Streaming            & 8  & 267 & 4 & 75 \\
Streaming            & 16 & 533 & 2 & 75 \\
\bottomrule
\end{tabular}
}
\endgroup

%% file: tables/supp_statistical_results.tex
\begin{table}[!b]
\centering
\caption{
\textbf{Task-level statistical comparison.}
Scores and 95\% confidence intervals are reported on a
0--100 scale, with 20 trials per method and task.
$\Delta$ denotes TouchCompass minus $N_0$-TWAM.
$p_{\mathrm{Holm}}$ is corrected jointly across eight tests;
bold values indicate $p_{\mathrm{Holm}}<0.05$.
}
\label{tab:statistical_results}
\small
\setlength{\tabcolsep}{6pt}
\renewcommand{\arraystretch}{1.12}
\begin{tabular}{@{}lcccc@{}}
\toprule
\textbf{Task} & \textbf{TouchCompass [95\% CI]} & \textbf{$\boldsymbol{N}_0$-TWAM [95\% CI]}
& $\boldsymbol{\Delta}$ & $\boldsymbol{p}_{\mathbf{Holm}}$ \\
\midrule
Gear assembly
& 85 [63.96, 94.76] & 35 [18.12, 56.71]
& $+50$ & \textbf{0.0245} \\
Cucumber peeling
& 83 [74.00, 91.00] & 59 [47.00, 71.00]
& $+24$ & \textbf{0.0349} \\
Vase wiping
& 85 [76.00, 93.00] & 67 [55.00, 78.00]
& $+18$ & 0.1372 \\
Fruit grasping
& 70 [48.10, 85.45] & 50 [29.93, 70.07]
& $+20$ & 0.9608 \\
USB insertion
& 75 [53.13, 88.81] & 55 [34.21, 74.18]
& $+20$ & 0.9608 \\
Brush writing
& 52 [39.00, 65.00] & 25 [15.00, 36.00]
& $+27$ & \textbf{0.0349} \\
Bottle uprighting
& 60 [38.66, 78.12] & 65 [43.29, 81.88]
& $-5$ & 1.0000 \\
Snap-fit assembly
& 80 [58.40, 91.93] & 50 [29.93, 70.07]
& $+30$ & 0.3834 \\
\bottomrule
\end{tabular}
\end{table}

%% file: figures/supp_statistical_results.tex
\begin{figure}[!htbp]
    \centering
    \includegraphics[width=\textwidth,pagebox=cropbox]{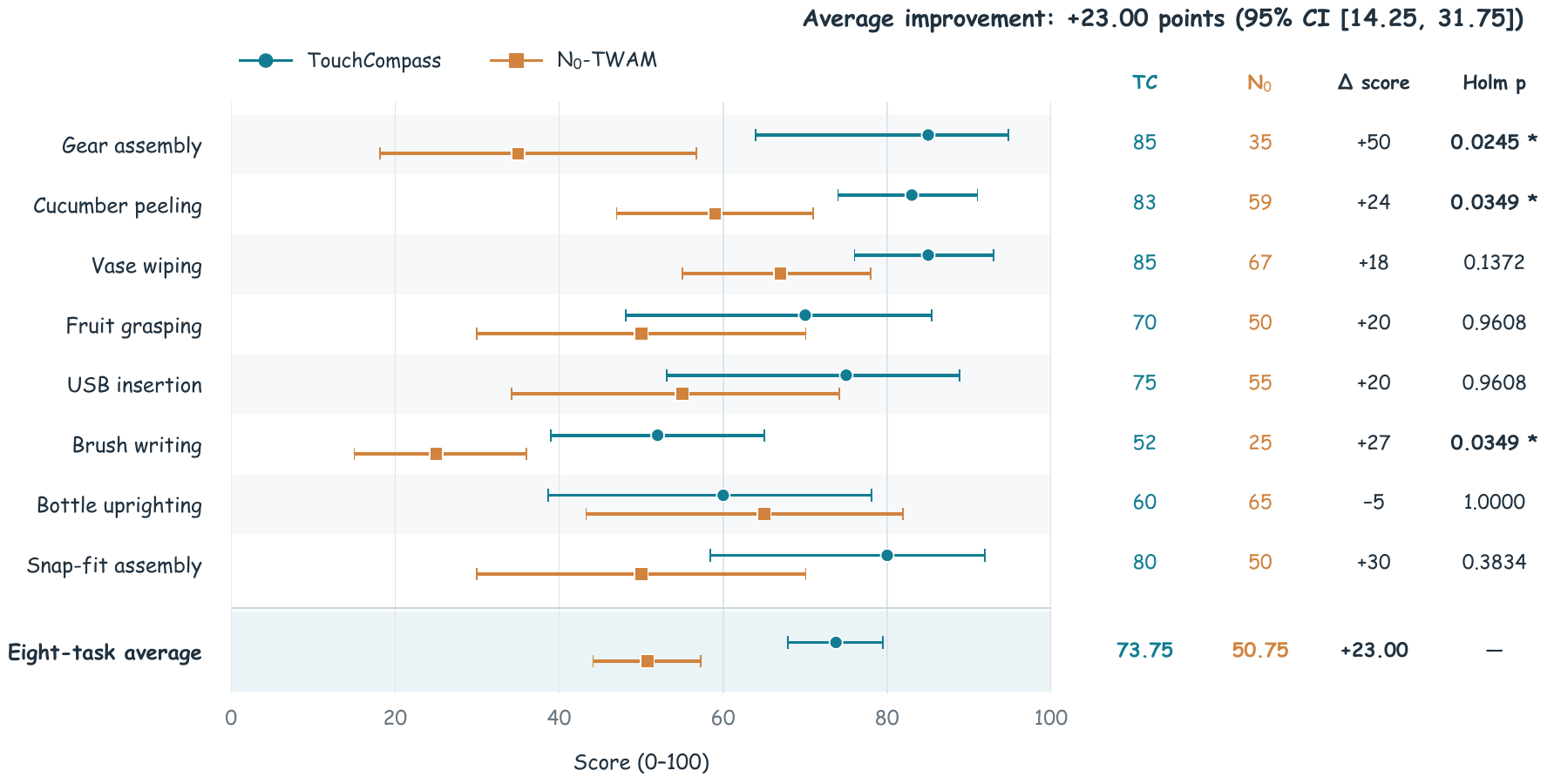}
    \caption{
    \textbf{Task scores and evaluation uncertainty.}
    Points denote mean scores and horizontal intervals denote 95\% confidence
    intervals for TouchCompass and $N_0$-TWAM on eight tasks and their equally
    weighted average. Stars mark gear assembly, cucumber peeling, and brush
    writing, where the task-level tests remain significant after Holm correction
    ($p_{\mathrm{Holm}}<0.05$); significance is not determined by confidence-interval overlap.
    The Average annotation reports the between-method improvement and its
    stratified bootstrap 95\% confidence interval: +23.00 [14.25, 31.75].
    }
    \label{fig:supp_statistical_results}
\end{figure}

%% file: figures/supp_representative_rollouts.tex
\begin{figure}[!ht]
    \centering
    \includegraphics[width=\textwidth,pagebox=cropbox]{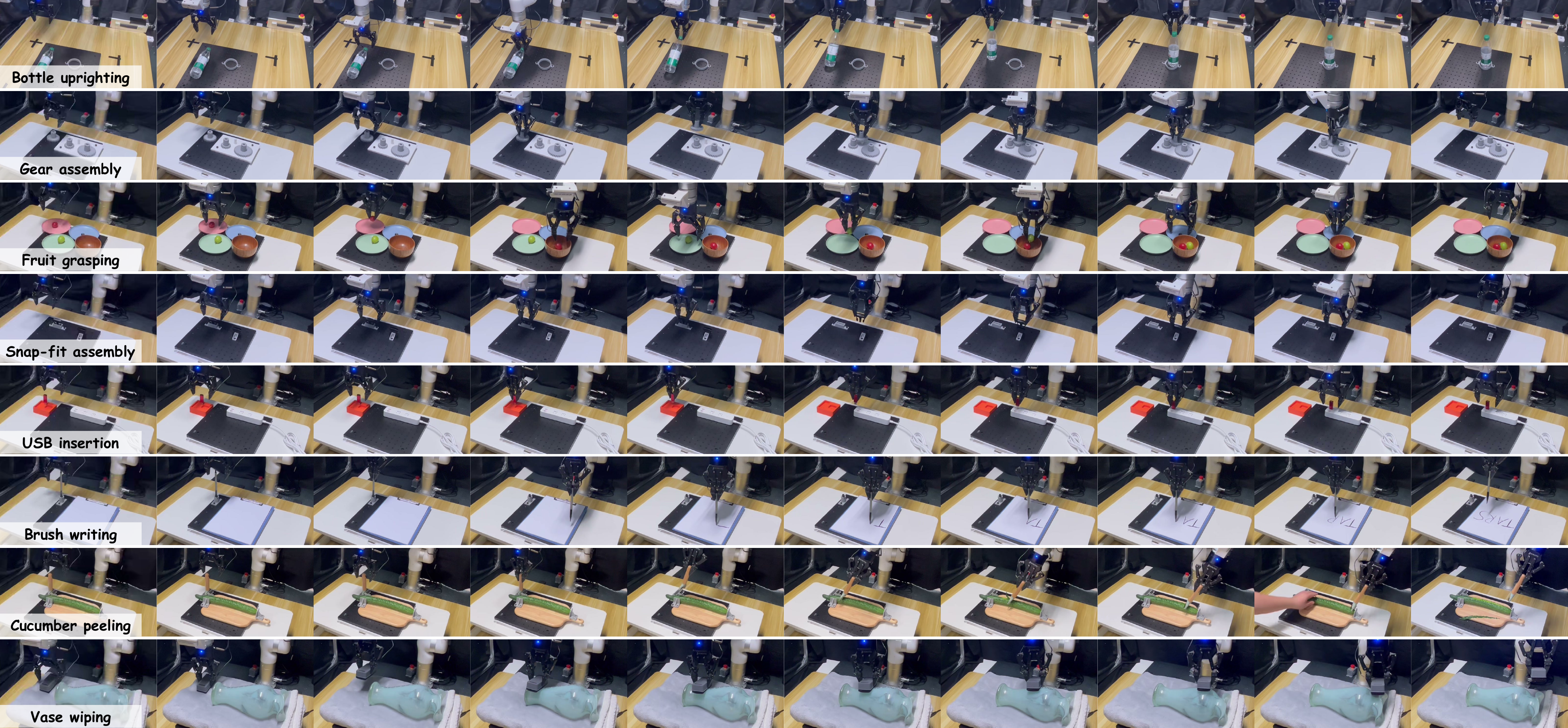}
    \caption{
    \textbf{Representative task executions.}
    Temporally ordered snapshots of TouchCompass performing
    the eight evaluation tasks.
    }
    \label{fig:representative_rollouts}
\end{figure}

%% file: figures/supp_prediction_examples.tex
\begin{figure}[!ht]
    \centering
    \includegraphics[width=\textwidth,pagebox=cropbox]{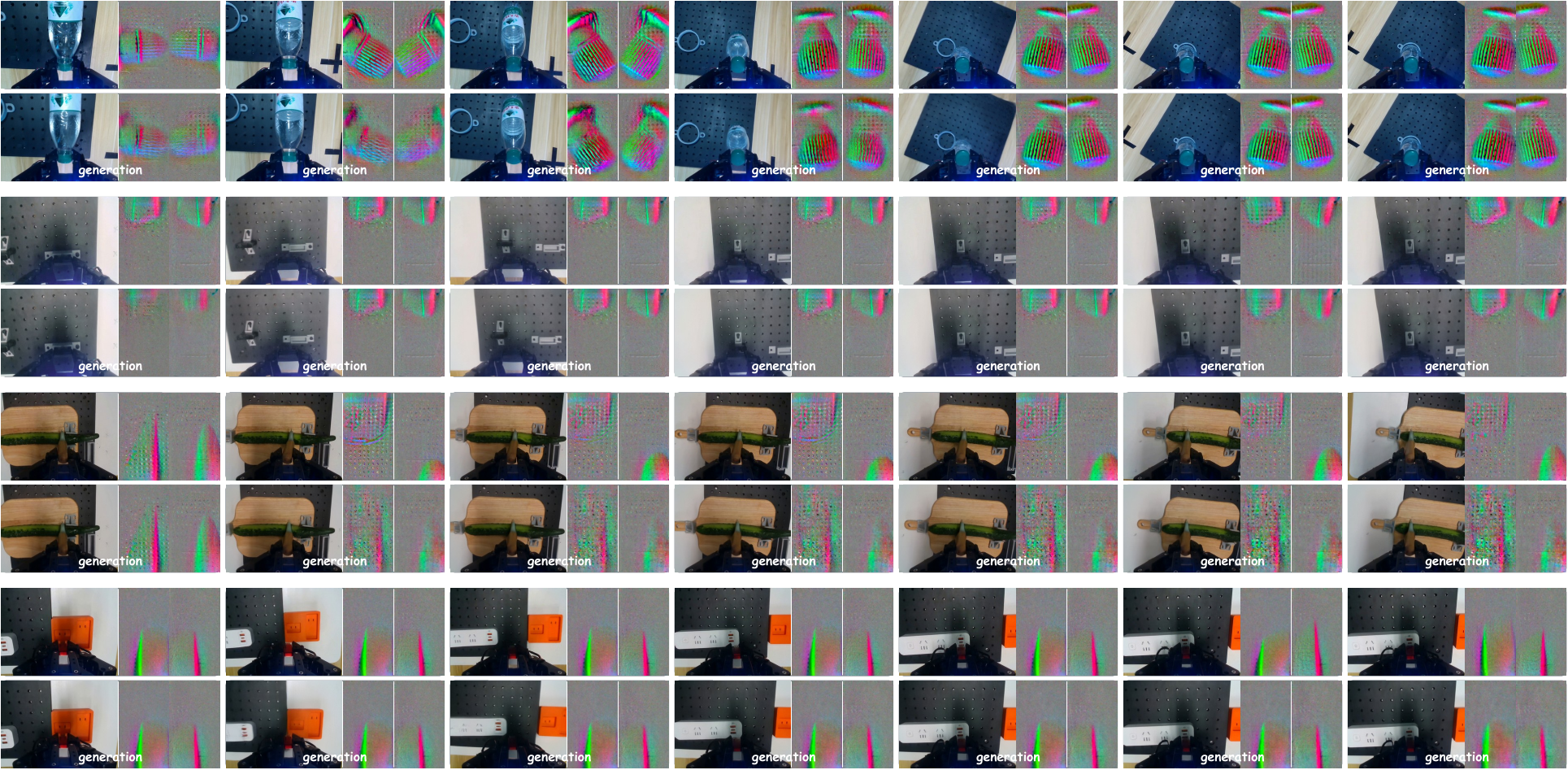}
    \caption{
    \textbf{Multimodal prediction examples.}
    VAE-decoded visual and tactile predictions are compared
    with temporally aligned observations on additional tasks.
    For each task, the upper and lower rows show observed and predicted visual and tactile frames, respectively, with time progressing from left to right.
    Frames in each column are temporally aligned.
    }
    \label{fig:prediction_examples}
\end{figure}

%% file: figures/supp_sim_prediction_motion.tex
\par\addvspace{6pt}
\noindent\begin{minipage}{\textwidth}
\captionsetup{type=figure}
    \centering
    \includegraphics[width=\textwidth,pagebox=cropbox]{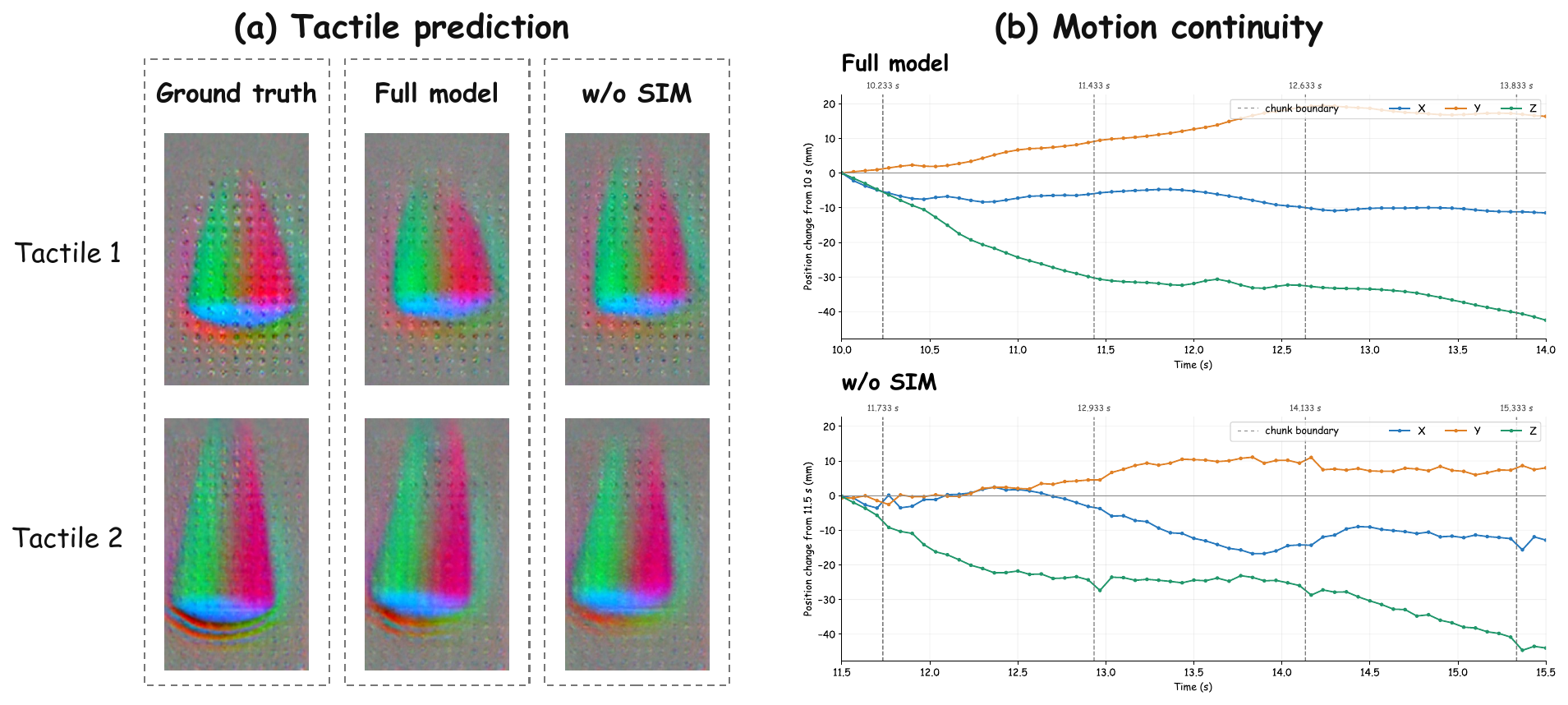}
    \caption{
    \textbf{Effect of SIM on tactile prediction and motion continuity.}
    CRAC remains enabled in both settings.
    (a) Open-loop tactile predictions under the same recorded interaction sequence, replayed in temporal order to simulate streaming observations.
    Both variants predict the same future timestamps and share the same ground truth.
    (b) End-effector target positions from separate real-robot rollouts, shown relative to the start of each displayed segment.
    Commands are issued at 15\,Hz; dashed vertical lines mark chunk boundaries.
    }
    \label{fig:sim_prediction_motion}
\end{minipage}\par
\addvspace{6pt}

%% file: figures/supp_vase_recovery.tex
\par\addvspace{10pt}
\noindent\begin{minipage}{\textwidth}
\captionsetup{type=figure}
    \centering
    \includegraphics[width=\textwidth,pagebox=cropbox]{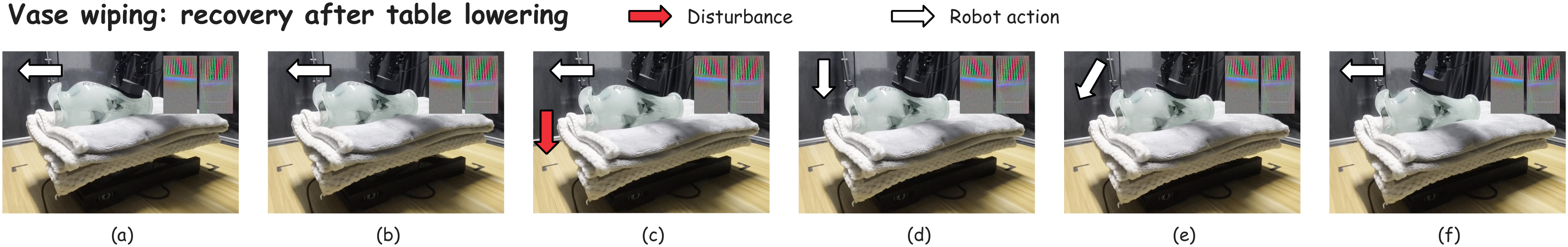}
    \caption{
    \textbf{Recovery from a table-height perturbation.}
    Lowering the table during vase wiping vertically displaces the vase.
    Sequential snapshots show the resulting contact change
    and the robot's adjustment before wiping resumes.
    }
    \label{fig:vase_recovery}
\end{minipage}\par
\addvspace{10pt}